\documentclass[letterpaper]{article} 
\usepackage[preprint]{aaai2027}
\usepackage[hyphens]{url}  
\usepackage{graphicx} 
\usepackage{natbib}  
\usepackage{caption} 
\usepackage{algorithm}
\usepackage{algorithmic}
\usepackage{amsmath,amssymb}
\usepackage{newfloat}
\usepackage{listings}
\DeclareCaptionStyle{ruled}{labelfont=normalfont,labelsep=colon,strut=off} 
\floatstyle{ruled}
\newfloat{listing}{tb}{lst}{}
\floatname{listing}{Listing}

\usepackage{booktabs}
\usepackage{multirow}
\usepackage{tcolorbox}

\title{FIRE: Fisher-Inspired Representation Enhancement \\
for Vision-Language Model Adaptation}
\author {
    Chenhao Ding\textsuperscript{\rm 1},
    Xin Jin\textsuperscript{\rm 2},
    Jizhou Han\textsuperscript{\rm 2}\corresponding,
    SongLin Dong\textsuperscript{\rm 3,\rm 4},
    Qiang Wang\textsuperscript{\rm 2},
    Lixin Xiu\textsuperscript{\rm 1},
    Yihong Gong\textsuperscript{\rm 2}
}
\affiliations {
    \textsuperscript{\rm 1}The University of Tokyo\\
    \textsuperscript{\rm 2}Xi'an Jiaotong University\\
    \textsuperscript{\rm 3}Shenzhen University of Advanced Technology\\
    \textsuperscript{\rm 4}Guangdong Provincial Key Laboratory of Computility Microelectronics\\
    ding225739@g.ecc.u-tokyo.ac.jp, jizhou\_han@stu.xjtu.edu.cn
}

\begin{document}

\maketitle

\begin{abstract}
Adapting CLIP to downstream tasks requires incorporating task-specific knowledge while preserving its generalization to novel classes and distribution shifts. However, existing methods largely overlook the relative optimization behavior of the visual and textual pathways. From an empirical Fisher perspective, we observe that global textual injection is often associated with substantial pathway-wise optimization asymmetry, reflected by markedly different parameter-normalized gradient sensitivities between the visual and textual pathways. Based on this observation, we propose \textbf{F}isher \textbf{I}nspired  \textbf{R}epresentation \textbf{E}nhancement (\textbf{FIRE}), which constructs a frozen, non-parametric multimodal memory from LLM-generated class descriptions and labeled visual prototypes. A hierarchical retrieval mechanism selects input-relevant semantic evidence, while a consistency-aware bounded calibration module regulates its contribution and retains the original CLIP prediction as an anchor. FIRE keeps the external descriptions, memory entries, and retrieval structure frozen, and optimizes only four $D$-dimensional channel-wise modulation vectors, totaling $4D$ scalar parameters. Extensive experiments demonstrate that FIRE substantially reduces modal asymmetry while achieving strong base-to-novel recognition and robust generalization under distribution shifts.
\end{abstract}

\section{Introduction}
\label{sec:introduction}
\begin{figure*}[h]
\centerline{\includegraphics[width=1\linewidth]{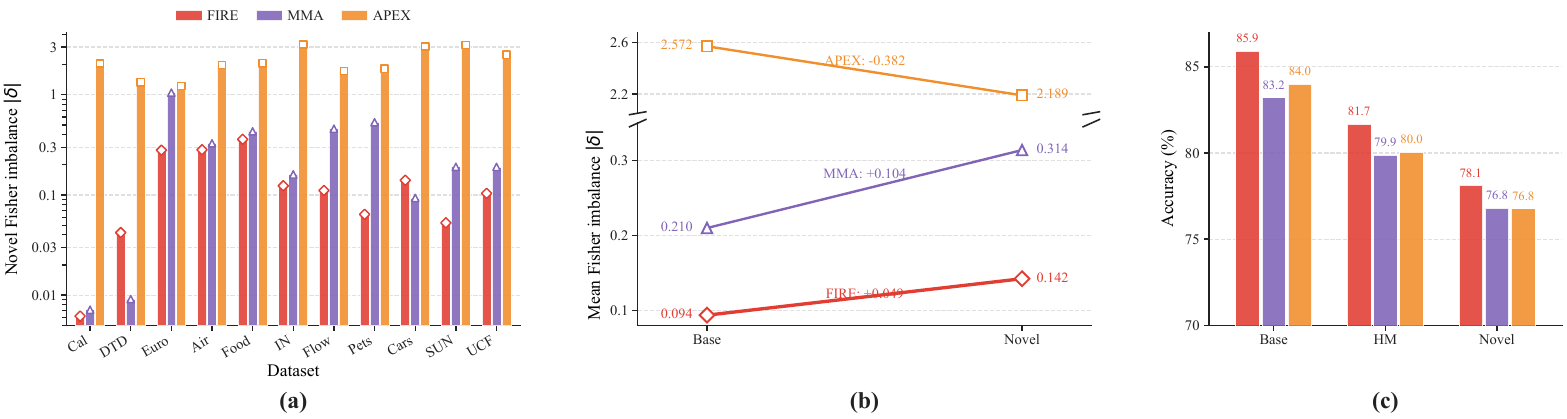}}
\caption{\textbf{Analysis of pathway-wise optimization asymmetry.}
(a) Dataset-wise Fisher imbalance $|\delta|$ on novel classes, where lower values indicate a smaller discrepancy in parameter-normalized gradient sensitivity between the visual and textual pathways.
(b) Mean $|\delta|$ on base and novel classes, with a broken vertical axis for APEX.
(c) Average Base, HM, and Novel accuracy.
The Fisher statistic is used only as a post-hoc diagnostic.}

\label{fig:head}
\end{figure*}

Vision-language models (VLMs) such as CLIP~\cite{clip} learn transferable multimodal representations via large-scale image--text alignment and excel at zero-shot recognition, yet frozen models often miss domain-specific patterns, fine-grained inter-class distinctions, and distribution shifts. Existing studies thus inject downstream knowledge through prompt learning or lightweight adapters~\cite{coop,maple,mma,sulora}, where the central challenge is to sharpen discrimination on base classes while preserving generalization to novel classes, unseen datasets, and distribution shifts.

Existing methods largely constrain adaptation through parameter-efficient designs~\cite{coop,cocoop,maple,prolog}, representation preservation~\cite{tcp}, or knowledge distillation~\cite{kgcoop,promptsrc,lpt}, while overlooking the relative optimization dynamics between the visual and textual pathways. Under limited downstream supervision, unequal local sensitivity across the two pathways induces imbalanced parameter-wise updates, a phenomenon we term \emph{modal optimization asymmetry}.

We quantify it via the average diagonal empirical Fisher information~\cite{fisher}, which measures the parameter-normalized gradient energy of each pathway. As shown in Fig.~\ref{fig:head}(a) and (b), MMA~\cite{mma}, which merely coordinates the original dual branches, and APEX~\cite{apex}, which further injects external textual knowledge, exhibit markedly different modality preferences: without external textual knowledge, the former remains balanced across pathways on base classes, yet its asymmetry amplifies sharply under base-to-novel transfer, indicating that such balance is difficult to sustain; injecting class descriptions globally, the latter retains substantially higher asymmetry despite a slight reduction on novel classes.

On one hand, external textual semantics are indeed valuable for novel-class recognition, as LLM-generated class descriptions~\cite{gpt} broaden semantic coverage and improve base-to-novel generalization. On the other hand, our observations suggest that globally and indiscriminately incorporating textual knowledge may aggravate pathway-wise sensitivity asymmetry, while jointly adapting both modalities does not necessarily ensure comparable optimization behavior. The key question is therefore not whether textual knowledge is introduced, but how: input-relevant semantic evidence should be selected, and its influence on adaptation and prediction bounded, preserving its benefits without aggravating modal imbalance.

Motivated by these observations, we propose \textbf{FIRE}, a \textbf{F}isher \textbf{I}nspired  \textbf{R}epresentation \textbf{E}nhancement framework. Following the principle of selecting relevant semantic evidence and controlling its influence, FIRE constructs a frozen, non-parametric multimodal memory offline using LLM-generated class descriptions and labeled visual prototypes. At inference time, a hierarchical retrieval mechanism selects semantic evidence relevant to each input. Retrieval consistency is then used to bound the contribution of a lightweight cross-modal calibration module. When the retrieved semantic reference agrees strongly with the visual query, a larger calibrated correction is permitted; otherwise, the prediction remains closer to the frozen description-enhanced branch.

Unlike APEX, which incorporates textual knowledge into trainable components or global statistics, FIRE stores the generated descriptions and multimodal memory entries as frozen representations. The retrieval-consistency coefficient is computed entirely from frozen quantities and therefore introduces no additional trainable parameters. Only a shared channel-wise transformation is optimized over the frozen visual and textual embeddings, while the memory content and retrieval process remain fixed throughout adaptation. The CLIP encoders, multimodal memory, and retrieval structure remain frozen, and only four $D$-dimensional channel-wise modulation vectors are optimized.

As shown in Fig.~\ref{fig:head}(a, b), FIRE keeps the average diagonal Fisher asymmetry small in overall magnitude across most datasets, with an equally low increase from base to novel classes, on which it attains strong base- and novel-class recognition performance (Fig.~\ref{fig:head}(c)). These results indicate that, compared with injecting all augmented knowledge globally, selectively retrieving external semantics and imposing bounded control over their influence trades a marginal cost in modal imbalance for reliable generalization. Our main contributions are summarized as follows:

\begin{itemize}
\item We introduce an average diagonal empirical Fisher diagnostic to characterize pathway-wise optimization asymmetry in vision-language model adaptation.

\item We propose FIRE, which combines multimodal memory with hierarchical retrieval to obtain instance-specific semantic references.

\item We design a retrieval-consistency-guided bounded calibration mechanism and demonstrate strong performance across base-to-novel, few-shot, cross-dataset, and domain-generalization benchmarks.
\end{itemize}

\section{Related Work}
\label{sec:related_work}

\noindent\textbf{Vision-Language Models.}
Recent advances in large-scale vision-language pre-training have led to powerful VLMs, such as CLIP~\cite{clip}, which learn transferable visual and textual representations through contrastive alignment on web-scale image-text pairs. Building upon this paradigm, FILIP~\cite{filip} enhances cross-modal alignment through token-level interactions, while BLIP~\cite{BLIP,blip2} further integrates vision-language understanding and generation via caption bootstrapping. Despite their strong zero-shot transferability, existing VLMs still exhibit limitations in cross-modal alignment and compositional reasoning~\cite{when_why}, motivating subsequent efforts on efficient downstream adaptation~\cite{sulora,xiu2,afa,grpo-vln,xiu1,algcd}.

\noindent\textbf{Base-to-Novel Generalization of VLMs.}
Under limited downstream supervision, VLMs often overfit base classes at the expense of novel-class transfer, leading to the base-to-novel (B2N) generalization problem~\cite{cocoop}. Early prompt-learning methods, such as CoOp~\cite{coop} and CoCoOp~\cite{cocoop}, learn continuous or image-conditioned prompts to improve adaptation. Subsequent approaches extend adaptation to both modalities through visual-textual prompts or adapters~\cite{maple,zzd,apex,mma,rmadapter}, while others preserve pretrained knowledge via regularization, distillation~\cite{promptsrc,prolog,rada}, or staged adaptation~\cite{2sfs}. Nevertheless, most methods encode downstream knowledge into global parameters or statistics, limiting their ability to selectively exploit instance-specific semantic evidence.

\noindent\textbf{External Knowledge and Non-Parametric Memories.}
Recent studies have explored augmenting VLMs with knowledge beyond learnable parameters. On the semantic side, large language models (LLMs)~\cite{gpt,touvron2023llama,bai2023qwen,deepseek} generate diverse class descriptions that provide additional category-level knowledge for recognizing novel concepts~\cite{algcd}. Meanwhile, non-parametric memories have emerged as an effective approach for storing external knowledge without introducing extensive additional parameters. Existing methods construct feature or prototype caches to enhance VLM adaptation by retrieving previously observed visual information~\cite{tda,mstta,soba}, with further improvements through Bayesian updating or spatial priors~\cite{bca}. 

However, existing memory-based approaches are mainly designed for test-time adaptation and rely on online pseudo-labeled samples to construct memories. Their flat memory structures and direct retrieval strategies make it difficult to selectively exploit reliable multimodal knowledge, especially in few-shot base-to-novel generalization scenarios. How to construct an offline multimodal memory that effectively integrates visual and semantic knowledge while supporting efficient retrieval remains largely unexplored.

\section{Method}
\label{sec:method}

\begin{figure*}[t]
    \centering
    \includegraphics[width=\linewidth]{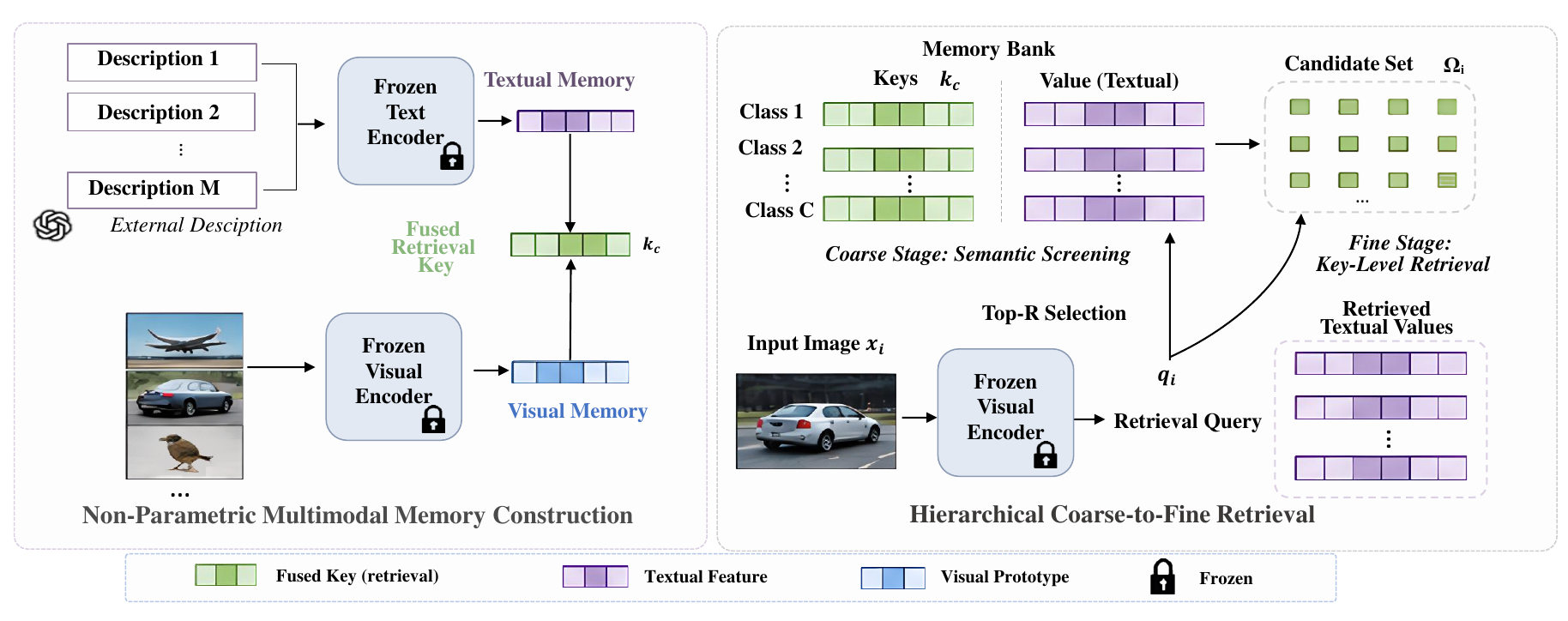}
\caption{\textbf{Memory construction and hierarchical retrieval in FIRE.}
LLM-generated descriptions form frozen textual values, while labeled samples provide visual prototypes for observed classes. Fused keys support Top-$R$ group screening and Top-$K$ retrieval, whose textual values are aggregated into an instance-conditioned semantic reference.}
    \label{fig:main}
\end{figure*}

Let
$\mathcal D_{\mathrm{base}}=\{(x_i,y_i)\}_{i=1}^{N}$ denote the
labeled downstream training set, with
$y_i\in\mathcal C_{\mathrm{base}}$. Let
$\mathcal C_{\mathrm{novel}}$ denote classes unseen during adaptation,
with
$\mathcal C_{\mathrm{base}}\cap\mathcal C_{\mathrm{novel}}=\varnothing$.
We use $\mathcal C$ to denote the active label set:
$\mathcal C=\mathcal C_{\mathrm{base}}$ during adaptation and
$\mathcal C=\mathcal C_{\mathrm{eval}}$ for a particular evaluation
split, where $\mathcal C_{\mathrm{eval}}$ is determined by the evaluation
protocol. We propose \textbf{FIRE}, a \textbf{F}isher
\textbf{I}nspired \textbf{R}epresentation
\textbf{E}nhancement framework that selectively exploits external textual
knowledge while preserving the pretrained representation space.

Fisher statistics serve only as post-hoc diagnostics and are not involved in training or inference. Motivated by the diagnosed asymmetry, FIRE stores external semantics in a frozen non-parametric memory and decouples evidence retrieval from semantic aggregation. Fused visual--textual keys retrieve relevant entries, whose textual values form an instance-conditioned semantic reference. Its consistency with the visual query bounds the calibrated correction to the frozen-space prediction. The CLIP encoders, memory, and retriever remain fixed, with only $4D$ channel-wise calibration parameters optimized.

\subsection{Preliminaries}
\label{sec:preliminaries}

\noindent\textbf{CLIP.}
CLIP~\cite{clip} employs a visual encoder $E_v(\cdot;\theta_v)$ and a text encoder $E_t(\cdot;\theta_t)$ to map images and texts into a shared $D$-dimensional embedding space. Both encoders remain frozen throughout adaptation. Given an input image $x_i$, we define its normalized visual representation as
\begin{equation}
\mathbf q_i=\operatorname{Norm}\!\left(E_v(x_i;\theta_v)\right),
\label{eq:retrieval_query}
\end{equation}
where $\operatorname{Norm}(\mathbf u)=\mathbf u/\|\mathbf u\|_2$. The representation $\mathbf q_i$ serves as the query for both retrieval and classification.

\subsection{Analysis and Motivation}
\label{sec:analysis_motivation}

We investigate whether the downstream objective exhibits comparable local
sensitivity along the visual and textual pathways. For a diagnostic set
$\mathcal S=\{(x_i,y_i)\}_{i=1}^{N_s}$, let
\begin{equation}
\ell_i
=
\operatorname{CE}
\left(
f(x_i),y_i
\right)
\end{equation}
denote the loss computed from the deployed logits of the method under
analysis. For modality $m\in\{v,t\}$, let
$\boldsymbol\phi_m\in\mathbb R^{P_m}$ collect the trainable parameters
assigned to that modality pathway, and define the per-sample gradient as
$\mathbf g_{i,m}=\nabla_{\boldsymbol\phi_m}\ell_i$. The diagonal empirical
Fisher and its parameter-normalized mean are estimated by
\begin{equation}
\begin{aligned}
\operatorname{diag}(\mathcal F_m)
&=
\frac{1}{N_s}
\sum_{i=1}^{N_s}
\mathbf g_{i,m}\odot\mathbf g_{i,m},\\
\overline{\mathcal F}_m
&=
\frac{1}{P_m}
\operatorname{tr}(\mathcal F_m)
=
\frac{1}{N_sP_m}
\sum_{i=1}^{N_s}
\|\mathbf g_{i,m}\|_2^2.
\end{aligned}
\label{eq:modality_fisher}
\end{equation}
Unlike the unnormalized trace, $\overline{\mathcal F}_m$ measures the
average gradient energy per pathway parameter and therefore reduces the
direct effect of different pathway sizes on the comparison.

We define the signed modality imbalance and its change under category shift
as
\begin{equation}
\delta
=
\log_{10}
\frac{\overline{\mathcal F}_t+\epsilon}
     {\overline{\mathcal F}_v+\epsilon},
\quad
\Delta|\delta|
=
|\delta_{\mathrm{novel}}|
-
|\delta_{\mathrm{base}}|,
\label{eq:fisher_imbalance}
\end{equation}
where $\epsilon$ is a small constant for numerical stability. A positive
$\delta$ indicates greater average gradient energy along the textual
pathway, whereas a negative value indicates greater average gradient
energy along the visual pathway. Its magnitude $|\delta|$ characterizes
pathway-level optimization asymmetry, and $\Delta|\delta|>0$ indicates
that the asymmetry increases under category shift.

This statistic quantifies local loss sensitivity per pathway parameter; it
does not measure semantic information, causal contribution, or prediction
importance. Moreover, it is computed only for post-hoc analysis and does
not participate in training, retrieval, or inference. As shown in
Fig.~\ref{fig:head}, competitive recognition accuracy does not necessarily
coincide with balanced pathway sensitivity. APEX exhibits substantially
larger $|\delta|$, while the mean imbalance of MMA increases from base to
novel classes. By contrast, FIRE yields lower imbalance on most datasets
and a relatively small base-to-novel increase while maintaining favorable
recognition accuracy. These observations motivate a selective enhancement strategy that avoids globally injecting all external semantics into the trainable adaptation process and instead bounds the magnitude of the calibrated correction on a per-instance basis.
\subsection{Non-Parametric Multimodal Memory}
\label{sec:multimodal_memory}

FIRE constructs a non-parametric multimodal memory that stores frozen class-level semantic representations separately from the trainable calibration parameters. For each class $c\in\mathcal C$, an external large language model generates $M$ multi-perspective descriptions $\{d_{c,j}\}_{j=1}^{M}$. We aggregate these descriptions into a normalized textual value:
\begin{equation}
\widetilde{\mathbf z}_{t,c}
=
\operatorname{Norm}\!\left(
\frac{1}{M}
\sum_{j=1}^{M}
E_t(d_{c,j};\theta_t)
\right).
\label{eq:text_memory}
\end{equation}
This class-level aggregation provides a compact semantic representation and avoids treating individual LLM-generated descriptions as independent memory entries.

For a class observed during downstream adaptation, let $\mathcal D_c=\{(x,y)\in\mathcal D_{\mathrm{base}}\mid y=c\}$ denote its labeled training samples. We summarize its visual characteristics using the normalized class prototype
\begin{equation}
\mathbf m_{v,c}
=
\operatorname{Norm}\!\left(
\frac{1}{|\mathcal D_c|}
\sum_{(x,y)\in\mathcal D_c}
E_v(x;\theta_v)
\right).
\label{eq:visual_prototype}
\end{equation}
The prototype captures class-specific visual evidence from the base training set and is computed only when labeled images are available.

To support cross-modal retrieval, FIRE combines the textual value with the corresponding visual prototype to form the memory key:
\begin{equation}
\mathbf k_c
=
\begin{cases}
\operatorname{Norm}\!\left(
\mathbf m_{v,c}+\widetilde{\mathbf z}_{t,c}
\right),
& |\mathcal D_c|>0,\\[1mm]
\widetilde{\mathbf z}_{t,c},
& |\mathcal D_c|=0.
\end{cases}
\label{eq:memory_key}
\end{equation}
Observed classes therefore use fused visual--textual keys, whereas unseen classes fall back to text-only keys. This design enables the same retrieval mechanism to operate on both base and novel classes without using any labeled novel-class images.

The resulting memory is $\mathcal B=\{(\mathbf k_c,\widetilde{\mathbf z}_{t,c})\}_{c\in\mathcal C}$, where $\mathbf k_c$ serves as the retrieval key for evidence selection and $\widetilde{\mathbf z}_{t,c}$ serves as the semantic value read after retrieval. All entries are constructed offline and remain fixed. During adaptation, the memory is built over $\mathcal C_{\mathrm{base}}$. For each evaluation split, the memory and its retrieval structure are reconstructed offline over the active label set $\mathcal C_{\mathrm{eval}}$, with text-only keys used for classes without labeled training images. The calibration parameters are learned exclusively from $\mathcal D_{\mathrm{base}}$ and transferred unchanged to evaluation.

\subsection{Hierarchical Coarse-to-Fine Retrieval}
\label{sec:hierarchical_retrieval}

To organize the memory into semantically coherent regions and reduce the number of key-level comparisons, FIRE partitions the memory keys offline into $G$ non-overlapping groups using K-means, with each group represented by the normalized centroid $\mathbf h_g=\operatorname{Norm}(|\mathcal P_g|^{-1}\sum_{c\in\mathcal P_g}\mathbf k_c)$. We use $\operatorname{Top}_{L}\{a_u:u\in\mathcal U\}$ to denote the indices of the $L$ largest scores.

\noindent\textbf{Coarse Retrieval.}
Given query $\mathbf q_i$, we first select the $R$ most relevant groups according to their cosine similarities and merge their entries into a candidate set:
\begin{equation}
\begin{aligned}
\mathcal G_R(x_i)
&=
\operatorname{Top}_{R}
\left\{
\mathbf q_i^\top\mathbf h_g:
g\in\{1,\ldots,G\}
\right\},\\
\Omega_i
&=
\bigcup_{g\in\mathcal G_R(x_i)}
\mathcal P_g.
\end{aligned}
\label{eq:coarse_retrieval}
\end{equation}

\noindent\textbf{Fine-Grained Retrieval.}
Within $\Omega_i$, the original memory keys are compared with the query. Setting $K_i=\min(K,|\Omega_i|)$, we retain the $K_i$ most relevant entries:
\begin{equation}
\mathcal I_i
=
\operatorname{Top}_{K_i}
\left\{
\mathbf q_i^\top\mathbf k_c:
c\in\Omega_i
\right\}.
\label{eq:fine_retrieval}
\end{equation}

The coarse stage screens semantically relevant memory groups, while the fine stage performs key-level retrieval within the resulting candidate set. Key similarities are used only for evidence selection and are not reused as aggregation weights, thereby decoupling retrieval from subsequent semantic aggregation.

\subsection{Retrieval-Guided Cross-Modal Calibration}
\label{sec:retrieval_alignment}

\noindent\textbf{Instance-Conditioned Semantic Reference.}
The textual values associated with the retrieved entries are uniformly aggregated into an instance-conditioned semantic reference. Its agreement with the visual query determines a bounded retrieval-consistency coefficient:
\begin{equation}
\widehat{\mathbf t}_i
=
\operatorname{Norm}\!\left(
\frac{1}{K_i}
\sum_{c\in\mathcal I_i}
\widetilde{\mathbf z}_{t,c}
\right),
\qquad
\rho_i
=
\frac{1+\mathbf q_i^\top\widehat{\mathbf t}_i}{2}
\in[0,1].
\label{eq:retrieval_guidance}
\end{equation}
\begin{table*}[t]
\centering
\small
\setlength{\tabcolsep}{10pt}

{
\begin{tabular}{lc|ccc|ccc|ccc}
\toprule
\multirow{2}{*}{\textbf{Method}}
& \multirow{2}{*}{\textbf{LLM Usage}}
& \multicolumn{3}{c|}{\textbf{Average across datasets}}
& \multicolumn{3}{c|}{\textbf{FGVC Aircraft}}
& \multicolumn{3}{c}{\textbf{EuroSAT}} \\
& & Base & New & HM
& Base & New & HM
& Base & New & HM \\
\midrule
CLIP
& $\times$
& 69.34 & 74.22 & 71.70
& 27.19 & 36.29 & 31.09
& 56.48 & 64.05 & 60.03 \\

CoOp
& $\times$
& 82.69 & 63.22 & 71.66
& 40.44 & 22.30 & 28.75
& 92.19 & 54.74 & 68.69 \\

MaPLe
& $\times$
& 82.28 & 75.14 & 78.55
& 37.44 & 35.61 & 36.50
& 94.07 & 73.23 & 82.35 \\

PromptSRC
& $\times$
& 84.26 & 76.10 & 79.97
& 42.73 & 37.87 & 40.15
& 92.90 & 73.90 & 82.32 \\

MMA
& $\times$
& 83.20 & 76.80 & 79.87
& 40.57 & 36.33 & 38.33
& 85.46 & \underline{82.34} & 83.87 \\

\quad \textit{MMA++} 
& \checkmark
& \textit{85.24} & \textit{76.80} & \textit{80.81}
& \textit{48.64} & \textit{38.05} & \textit{42.70}
& \textit{94.55} & \textit{75.97} & \textit{84.25} \\

2SFS
& $\times$
& \underline{85.55} & 75.48 & 80.20
& \textbf{47.48} & 35.51 & \underline{40.63}
& \underline{96.91} & 67.09 & 79.29 \\

RMAdapter
& $\times$
& 84.52 & \underline{77.36} & 80.62
& 43.20 & 37.20 & 39.76
& 92.17 & 78.33 & 84.69 \\

APEX
& \checkmark
& 83.99 & 76.76 & 80.04
& 42.69 & 35.21 & 38.59
& 92.83 & 79.89 & \underline{85.88} \\

HPT
& \checkmark
& 84.32 & 76.86 & 80.23
& 42.68 & \underline{38.13} & 40.28
& 94.24 & 77.12 & 84.82 \\

ProLoG
& \checkmark
& 84.77 & 76.89 & \underline{80.64}
& 43.43 & 37.76 & 40.39
& 93.87 & 78.86 & 85.67 \\
\midrule

\textbf{FIRE (ours)}
& \checkmark
& \textbf{85.92} & \textbf{78.12} & \textbf{81.68}
& \underline{46.70} & \textbf{38.97} & \textbf{42.49}
& \textbf{96.97} & \textbf{86.70} & \textbf{91.55} \\
\bottomrule
\end{tabular}
}
\caption{\textbf{Comparison of FIRE with previous SOTA methods on the
Base-to-Novel generalization benchmark.}
LLM Usage indicates whether an external LLM is employed to generate
auxiliary textual knowledge. The best results are \textbf{bolded}, and
the second-best results are \underline{underlined}.}
\label{tab:b2n_main}
\end{table*}
\begin{figure*}[!t]
\centerline{\includegraphics[width=1\linewidth]{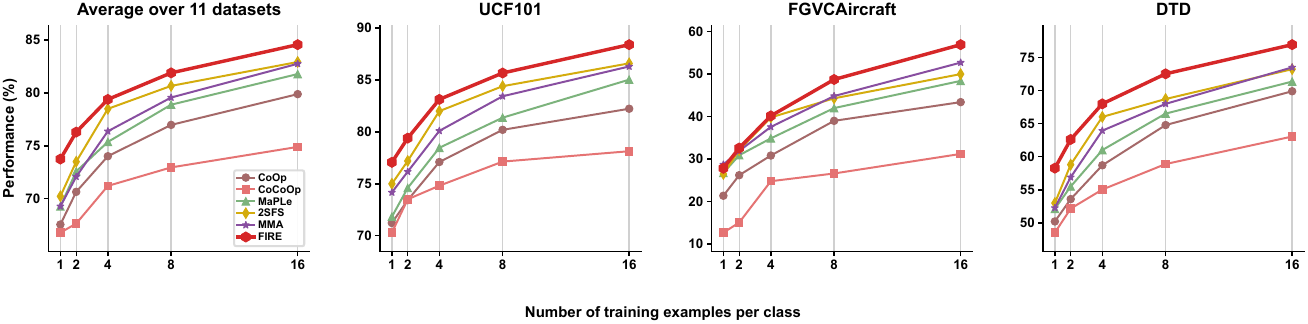}}
\caption{\textbf{Few-shot learning performance on 11 downstream datasets.} We report results of FIRE and previous methods under 1, 2, 4, 8, and 16-shot settings, together with the average over all datasets.}
\label{fig:fewshot}
\end{figure*}
Uniform aggregation prevents highly ranked entries from being amplified twice by the same similarity signal. The coefficient $\rho_i$ measures consistency rather than calibrated confidence: stronger visual--textual agreement permits a larger contribution from the calibration branch.

\noindent\textbf{Channel-Wise Feature Calibration.}
Although CLIP embeds images and texts into a shared space, a residual modality gap may persist and become amplified during downstream adaptation~\cite{when_why}. Following feature-wise linear modulation~\cite{film}, FIRE introduces two pairs of learnable vectors, $\boldsymbol\gamma_v,\boldsymbol\beta_v\in\mathbb R^D$ for the visual pathway and $\boldsymbol\gamma_t,\boldsymbol\beta_t\in\mathbb R^D$ for the textual pathway:
\begin{equation}
\begin{aligned}
\mathbf q_i^{\mathrm{cal}}
&=
\operatorname{Norm}\!\left(
\boldsymbol\gamma_v\odot\mathbf q_i+\boldsymbol\beta_v
\right),\\
\mathbf z_{t,c}^{\mathrm{cal}}
&=
\operatorname{Norm}\!\left(
\boldsymbol\gamma_t\odot\widetilde{\mathbf z}_{t,c}
+\boldsymbol\beta_t
\right),
\end{aligned}
\label{eq:feature_calibration}
\end{equation}
where $\odot$ denotes element-wise multiplication. These vectors are shared across all samples and classes. We initialize $\boldsymbol\gamma_v$ and $\boldsymbol\gamma_t$ to ones and $\boldsymbol\beta_v$ and $\boldsymbol\beta_t$ to zeros, so the module starts from an identity mapping and introduces only $4D$ trainable parameters.

\noindent\textbf{Consistency-Guided Prediction.}
The frozen and calibrated branches produce logits $z_{i,c}^{0}=\lambda_{\mathrm{CLIP}}\mathbf q_i^\top\widetilde{\mathbf z}_{t,c}$ and $z_{i,c}^{\mathrm{cal}}=\lambda_{\mathrm{CLIP}}(\mathbf q_i^{\mathrm{cal}})^\top\mathbf z_{t,c}^{\mathrm{cal}}$, respectively, where $\lambda_{\mathrm{CLIP}}$ is the frozen CLIP logit scale. FIRE uses retrieval consistency to bound the calibrated residual:
\begin{equation}
\begin{aligned}
z_{i,c}
&=
z_{i,c}^{0}
+
\alpha\rho_i
\left(
z_{i,c}^{\mathrm{cal}}-z_{i,c}^{0}
\right)\\
&=
(1-\alpha\rho_i)z_{i,c}^{0}
+
\alpha\rho_i z_{i,c}^{\mathrm{cal}},
\qquad
\alpha\in[0,1].
\end{aligned}
\label{eq:aligned_prediction}
\end{equation}

The original CLIP prediction thus serves as an anchor, with the calibration weight bounded by $\alpha\rho_i\in[0,\alpha]$: weak retrieval consistency favors the frozen branch, whereas strong consistency permits a larger calibrated correction. During adaptation, $\mathbf z_i=[z_{i,c}]_{c\in\mathcal C_{\mathrm{base}}}$ is optimized using cross-entropy. Since $\rho_i$ is derived entirely from frozen components, only the $4D$ channel-wise calibration parameters are updated.

\noindent\textbf{Inference.}
At inference, query $\mathbf q_i$ retrieves $\mathcal I_i$, whose textual values determine $\widehat{\mathbf t}_i$ and $\rho_i$. The original and calibrated logits are then combined using Eq.~\eqref{eq:aligned_prediction}. For each evaluation split, the memory and K-means index are constructed offline over the active label set, using fused keys for seen classes and text-only keys for unseen classes. All frozen components remain fixed, and the calibration parameters learned on base classes are transferred unchanged.

\begin{table*}[!t]
\centering
\small
\setlength{\tabcolsep}{5pt}
{
\begin{tabular}{l | c | cccccccccccc}
\toprule
 & \textbf{Source} & \multicolumn{11}{c}{\textbf{Target}} \\
\cmidrule(lr){2-2} \cmidrule(l){3-13}
Method & \textbf{ImNet} & \textbf{Ave.} & \textbf{Caltech} & \textbf{Pets} & \textbf{Cars} & \textbf{Flowers} & \textbf{Food} & \textbf{Aircraft} & \textbf{SUN397} & \textbf{DTD} & \textbf{EuroSAT} & \textbf{UCF} \\
\midrule
CoOp      & 71.51 & 63.88 & 93.70 & 89.14 & 64.51 & 68.71 & 85.30 & 18.47 & 64.15 & 41.92 & 46.39 & 66.55 \\
MaPLe     & 70.72 & 66.30 & 93.53 & 90.49 & 65.57 & 72.23 & 86.20 & 24.74 & 67.01 & 46.49 & 48.06 & 68.69 \\
PromptSRC & 71.27 & 65.81 & 93.60 & 90.25 & 65.70 & 70.25 & 86.15 & 23.90 & 67.10 & 46.87 & 45.50 & 68.75 \\
MMA       & 71.00 & 66.61 & 93.80 & 90.30 & 66.13 & 72.07 & 86.12 & 25.33 & 68.17 & 46.57 & 49.24 & 68.32 \\

APEX      & \underline{72.00} & 66.16 & \underline{94.46} & 90.06 & 65.46 & 71.58 & 86.44 & 24.44 & 67.20 & 45.70 & 47.58 & 68.80 \\
TCP       & 71.40 & 66.29 & 93.97 & 91.25 & 64.69 & 71.21 & \textbf{86.69} & 23.45 & 67.15 & 44.35 & 51.45 & 68.73 \\
HPT       & 71.72 & \underline{67.74} & 94.20 & \textbf{92.63} & \underline{66.33} & \textbf{74.84} & 86.21 & \underline{25.68} & \textbf{68.75} & \textbf{50.87} & 47.36 & \textbf{70.50} \\
RMAdapter & 71.37 & 67.56 & 94.10 & 90.85 & 65.80 & 72.65 & 86.33 & 24.90 & \underline{68.36} & 47.33 & \underline{51.50} & 69.96 \\
ProLoG    & 71.06 & 66.43 & 94.35 & 90.44 & 66.21 & 72.41 & 86.46 & 23.69 & 67.51 & 45.39 & 48.16 & 69.67 \\
\midrule
\textbf{FIRE (ours)} & \textbf{72.03} & \textbf{67.84} & \textbf{94.87} & \underline{91.60} & \textbf{66.47} & \underline{73.53} & \underline{86.67} & \textbf{26.00} & 67.90 & \underline{47.47} & \textbf{53.90} & \underline{69.97} \\
\bottomrule
\end{tabular}
}
\caption{\textbf{Comparison with previous SOTA methods on cross-dataset transfer across 11 datasets.}}
\label{tab:cross_dataset}
\end{table*}

\section{Experiments}
\label{sec:experiments}

\subsection{Experimental Setup}
\label{sec:exp_setup}
\noindent\textbf{Benchmark.} We adopt the standard evaluation protocols established by prior prompt-learning studies~\citep{coop,cocoop} and assess our method on 4 widely adopted benchmarks: \textit{\textbf{Base-to-Novel Generalization}}, \textit{\textbf{Few-shot Learning}}, \textit{\textbf{Cross-Dataset Transfer}}, and \textit{\textbf{Domain Generalization}}. All compared methods share the same CLIP~\citep{clip} backbone to guarantee a fair comparison. \textbf{Implementation details, benchmark details, baselines are deferred to the Appendix.}

\subsection{Base-to-Novel Generalization}

Table~\ref{tab:b2n_main} reports the average results over 11 datasets, with full per-dataset results provided in the Appendix. FIRE surpasses the previous state-of-the-art method ProLoG by \textbf{1.15\%}, \textbf{1.25\%}, and \textbf{1.04\%} on base accuracy, novel accuracy, and HM, respectively, establishing a new state of the art.

FIRE achieves 85.92\% Base accuracy, 78.12\% Novel accuracy, and an HM of 81.68\%. Compared with the strongest previous result for each metric, FIRE improves Base accuracy by 1.15\% over ProLoG, Novel accuracy by 0.76\% over RMAdapter, and HM by 1.04\% over ProLoG. These results are consistent with the design goal of combining selective semantic retrieval with consistency-guided bounded calibration. The benefit is particularly evident on EuroSAT, where FIRE achieves an HM of 91.55\%.

\begin{table}[t]
\centering
\small
\setlength{\tabcolsep}{5pt}
{
\begin{tabular}{l | c | ccccc}
\toprule
 & \textbf{Source} & \multicolumn{5}{c}{\textbf{Target}} \\
\cmidrule(lr){2-2} \cmidrule(l){3-7}
Method & \textbf{ImNet} & \textbf{-V2} & \textbf{-S} & \textbf{-A} & \textbf{-R} & \textbf{Ave.} \\
\midrule
CLIP      & 66.73 & 60.83 & 46.15 & 47.77 & 73.96 & 57.17 \\
CoOp      & 71.51 & 64.20 & 47.99 & 49.71 & 75.21 & 59.28 \\
MaPLe     & 70.72 & 64.07 & 49.15 & 50.90 & 76.98 & 60.26 \\
PromptSRC & 71.27 & 64.35 & 49.55 & 50.90 & \underline{77.80} & 60.65 \\
MMA       & 71.00 & 64.33 & 49.13 & 51.12 & 77.32 & 60.48 \\

APEX      & \underline{72.00} & \underline{64.70} & 48.48 & 50.68 & 76.76 & 60.16 \\
RMAdapter & 71.37 & 64.45 & 49.50 & \underline{51.21} & 77.70 & \underline{60.71} \\
ProLoG    & 71.06 & 64.36 & \textbf{49.64} & 51.05 & 77.50 & 60.64 \\
HPT       & 71.72 & \textbf{65.25} & 49.36 & 50.85 & 77.38 & \underline{60.71} \\
\midrule
\textbf{FIRE (ours)} & \textbf{72.03} & \underline{64.70} & \underline{49.60} & \textbf{51.63} & \textbf{77.93} & \textbf{60.97} \\
\bottomrule
\end{tabular}
}
\caption{\textbf{Comparison with previous SOTA methods on domain generalization across 4 datasets.}}
\label{tab:domain_generalization}
\end{table}
\subsection{Cross-Dataset Transfer}
\label{sec:cross_dataset}

As shown in Table~\ref{tab:cross_dataset}, FIRE achieves \textbf{72.03\%} accuracy on ImageNet and consistently outperforms previous methods across almost all target datasets, attaining the highest average accuracy of \textbf{68.22\%}.  These results demonstrate that FIRE provides strong average cross-dataset transfer without using target labels or performing target-domain parameter updates.

\subsection{Domain Generalization}

As summarized in Table~\ref{tab:domain_generalization}, FIRE achieves an average accuracy of \(60.97\%\) and delivers comparable performance across all evaluated domain-generalization benchmarks. These results suggest that bounding the calibrated correction with retrieval consistency helps preserve robustness under distribution shifts.

\subsection{Few-Shot Learning}

As shown in Fig.~\ref{fig:fewshot}, FIRE achieves the best average performance across all shot settings on the 11 datasets, with particularly pronounced gains in the 1-shot and 2-shot regimes. FIRE keeps the CLIP encoders and multimodal memory frozen and optimizes only $4D$ scalar calibration parameters, reducing the number of trainable degrees of freedom under scarce supervision. The retrieval-consistency coefficient further limits the contribution of the calibrated branch when the retrieved semantic reference is weakly aligned with the visual query. \textbf{Detailed results are provided in the Appendix.}

\subsection{Ablation Analysis}
\label{sec:analysis}
Unless otherwise stated, all ablation experiments follow the Base-to-Novel protocol and are averaged over four representative datasets (EuroSAT, DTD, FGVC Aircraft, and UCF101), which we find to be the most sensitive to the fusion strategy.

\noindent\textbf{Effectiveness of Each Component.}
Table~\ref{tab:module_ablation} evaluates the contribution of each component in FIRE. Starting from CLIP with an HM of \(55.34\%\), introducing the multimodal memory substantially improves the HM to \(65.53\%\). Adding cross-modal calibration (CMC) further raises the Base, Novel, and HM scores to \(77.73\%\), \(65.93\%\), and \(71.35\%\), respectively, demonstrating the benefit of retrieving instance-relevant semantic references. Finally, hierarchical coarse-to-fine (HC) retrieval achieves the best performance, reaching \(79.24\%\) Base, \(67.73\%\) Novel, and \(72.94\%\) HM. Overall, the full FIRE improves HM by \(17.60\) points over CLIP, confirming the complementary contributions of multimodal memory, hierarchical retrieval, and cross-modal calibration.

\paragraph{Efficiency Analysis.}
Table~\ref{tab:efficiency_comparison} compares FIRE with representative adaptation methods in terms of trainable parameters, inference throughput, and base-to-novel performance. FIRE optimizes only four $D$-dimensional channel-wise modulation vectors, corresponding to $4D$ scalar parameters. The frozen and calibrated branches share the same CLIP image feature, and therefore FIRE does not require an additional image-encoder forward pass. Its extra inference cost consists of centroid-level screening, key-level retrieval within the candidate groups, channel-wise affine transformations, and the computation of calibrated logits. FIRE achieves 1,469 FPS with a batch size of 100 while obtaining the highest HM among the compared methods, demonstrating a favorable efficiency--generalization trade-off.

\noindent\textbf{Hyperparameter Sensitivity.}
The results show that FIRE is generally robust to both $\alpha$ and $K$. As $\alpha$ increases, the overall performance improves, while the default setting $\alpha=0.7$ achieves a good balance between the Base and Novel classes. For the retrieval size, $K=4$ yields the best Novel and HM performance, whereas further increasing $K$ brings no clear improvement. Therefore, we adopt $\alpha=0.7$ and $K=4$ as the default settings.

\begin{table}[!t]
\centering
\small
\setlength{\tabcolsep}{3pt}
\begin{tabular}{lccc}
\toprule
\textbf{Method} & \textbf{Base} & \textbf{Novel} & \textbf{HM} \\
\midrule
CLIP       & 51.86 & 59.44 & 55.34 \\
\quad + (1) Memory  & 68.53 & 62.78 & 65.53 \\
\quad + (1) + (2) CMC   & 71.73 & 65.39 & 68.41 \\
\midrule
\quad + (1) + (2) + (3) HC Retrieval (full FIRE)  & \textbf{79.24} & \textbf{67.73} & \textbf{72.94} \\ 		
\bottomrule
\end{tabular}
\caption{\textbf{Ablation study of the key components in FIRE}, averaged over four representative datasets (EuroSAT, DTD, FGVC Aircraft, and UCF101).}
\label{tab:module_ablation}
\end{table}

\begin{table}[!t]
\centering
\small
\setlength{\tabcolsep}{6pt}
\begin{tabular}{cccc|cccc}
\toprule
$\alpha$ & \textbf{Base} & \textbf{Novel} & \textbf{HM}
& $K$ & \textbf{Base} & \textbf{Novel} & \textbf{HM} \\
\midrule
0.1
& 74.62 & 65.84 & 69.88
& 1
& 76.88 & 66.31 & 71.12 \\

0.3
& 76.91 & 66.57 & 71.29
& 2
& 78.06 & 67.02 & 72.05 \\

0.5
& 78.35 & 67.16 & 72.24
& 4$^{\dagger}$
& 79.24 & \textbf{67.73} & \textbf{72.94} \\

0.7$^{\dagger}$
& 79.24 & \textbf{67.73} & \textbf{72.94}
& 6
& \textbf{79.48} & 67.21 & 72.71 \\

1.0
& \textbf{79.51} & 67.02 & 72.61
& 8
& 78.91 & 66.84 & 72.29 \\
\bottomrule
\end{tabular}
\caption{\textbf{Sensitivity analysis of the calibration coefficient $\alpha$ and retrieval size $K$}, averaged over four representative datasets. $\dagger$ denotes the default setting.}
\label{tab:hyper_table}
\end{table}

\begin{table}[t]
\centering
\small
\setlength{\tabcolsep}{7pt}
\renewcommand{\arraystretch}{1.12}
\begin{tabular}{@{}lrrrrr@{}}
\toprule
\textbf{Method}
& \textbf{\#Param.}

& \textbf{FPS}
& \textbf{Base}
& \textbf{Novel}
& \textbf{HM} \\
\midrule
MaPLe     & 3.56M  & 1758 & 82.28 & 75.14 & 78.55 \\
PromptSRC & 46K    & 1764 & 84.26 & 76.10 & 79.97 \\
TCP       & 332K    & 951  & 84.13 & 75.36 & 79.51 \\
MMA       & 675K   & 689  & 83.20 & 76.80 & 79.87 \\
\quad MMA++ & 675K   & 654  & 85.24 & 76.80 & 80.81 \\
\midrule
\textbf{FIRE (ours)}
& $\mathbf{2.05K}$
& 1469
& \textbf{85.92}
& \textbf{78.12}
& \textbf{81.68} \\
\bottomrule
\end{tabular}
\caption{\textbf{Efficiency and base-to-novel generalization.}
 FPS is measured with a batch size of 100.}
\label{tab:efficiency_comparison}
\end{table}

\begin{figure}[!t]
\centering
\includegraphics[width=1\linewidth]{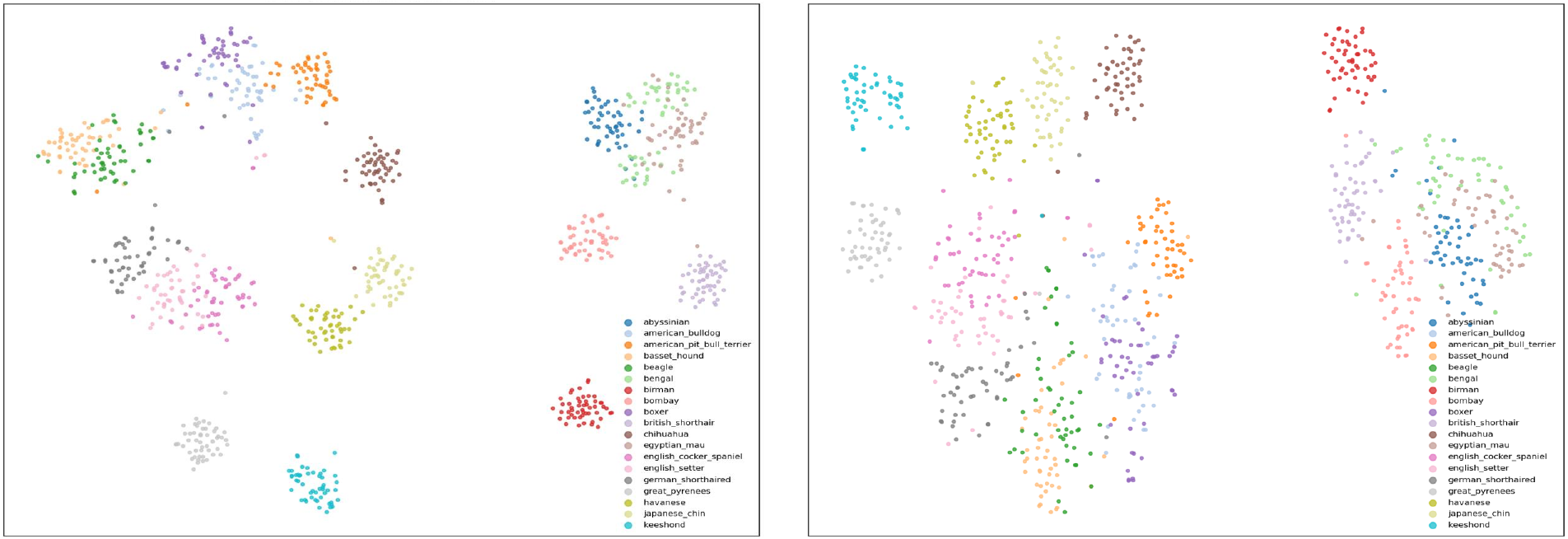}\\
{\small (a) t-SNE comparisons on base classes}\\[6pt]
\includegraphics[width=1\linewidth]{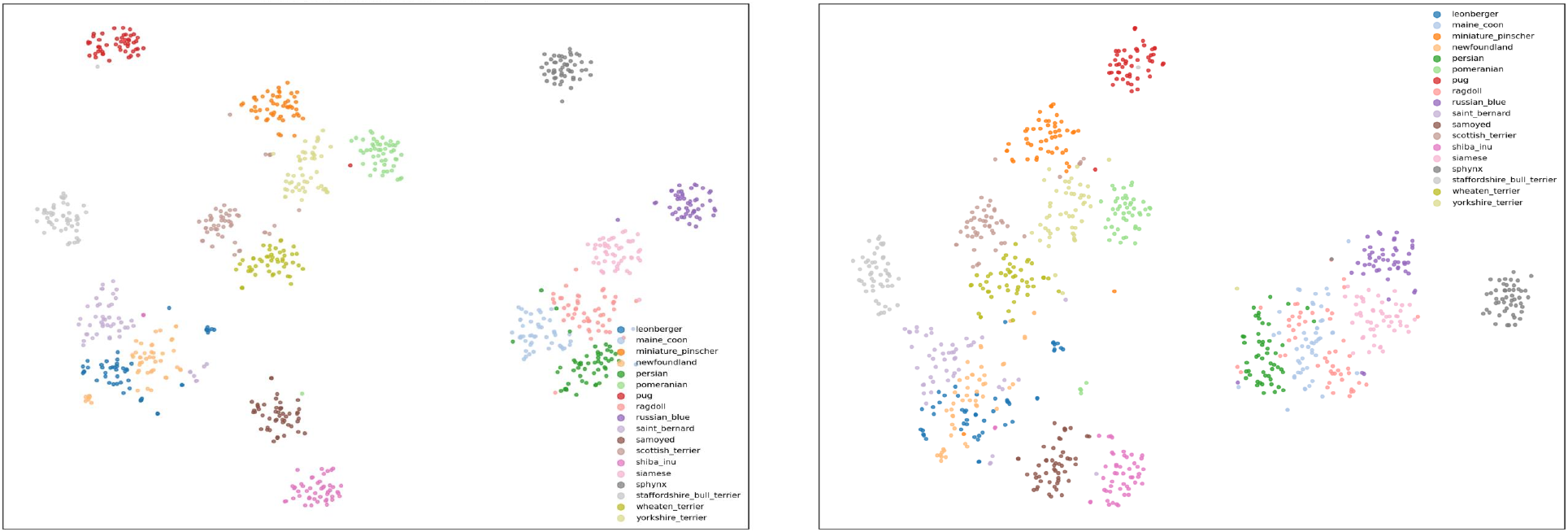}\\
{\small (b) t-SNE comparisons on novel classes}
\caption{\textbf{t-SNE visualization of image features on Flowers102.} We compare the frozen CLIP (right) with FIRE (left) on (a) base classes and (b) novel classes.}
\label{fig:tsne}
\end{figure}

\noindent\textbf{Feature Visualization.} To qualitatively examine how FIRE reshapes the representation space, we visualize the image features on Flowers102 with t-SNE in Fig.~\ref{fig:tsne}, comparing the frozen CLIP with FIRE on both base and novel classes. On base classes, the features produced by FIRE form visibly tighter and better-separated clusters than those of frozen CLIP, reflecting the task-specific discriminability acquired by the adapted branch. A similar qualitative pattern is observed on novel classes: in the two-dimensional t-SNE projection, FIRE produces visually more compact clusters and clearer inter-class separation than the frozen baseline. This qualitative observation is consistent with the quantitative improvements on both base and novel classes, although the t-SNE projection alone does not establish preservation of the full high-dimensional representation geometry.

\noindent\textbf{Additional Analyses.}Beyond the main results, the Appendix provides full per-dataset results, implementation details, and further experimental analyses.

\section{Conclusion}

We identify modal optimization asymmetry in CLIP adaptation and propose FIRE to improve generalization. FIRE retrieves instance-relevant semantics from a frozen non-parametric memory, performs hierarchical coarse-to-fine retrieval, and controls their contribution through retrieval-consistency-guided calibration. Meanwhile, the original CLIP prediction is preserved as an anchor to retain pretrained knowledge. Extensive experiments across Base-to-Novel, few-shot, domain-generalization, and cross-dataset settings demonstrate the effectiveness and robustness of FIRE.

\textbf{Limitation.}
FIRE is currently evaluated on CLIP-based image classification. Extending it to LVLMs and broader multimodal tasks remains future work.

\section*{Acknowledgments}
This work was supported by the JST SPRING, Japan, under Grant No. JPMJSP2108, the Generation Artificial Intelligence–National Science and Technology Major Project under Grant No. 2026ZD0125000, the National Natural Science Foundation of China under Grant No. 62606333, the Guangdong Provincial Key Laboratory of Computility Microelectronics under Grant No. 2024B1212010007, and the Guangdong Provincial Key Areas Project of Regular Higher Educational Institutions under Grant No. 2025ZDZX3029.

\bibliography{aaai2027}

\begin{thebibliography}{52}
\providecommand{\natexlab}[1]{#1}

\bibitem[{Bai et~al.(2023)Bai, Bai, Chu, Cui, Dang, Deng, Fan, Ge, Han, Huang et~al.}]{bai2023qwen}
Bai, J.; Bai, S.; Chu, Y.; Cui, Z.; Dang, K.; Deng, X.; Fan, Y.; Ge, W.; Han, Y.; Huang, F.; et~al. 2023.
\newblock Qwen technical report.
\newblock \emph{arXiv preprint arXiv:2309.16609}.

\bibitem[{Bossard, Guillaumin, and Van~Gool(2014)}]{food101}
Bossard, L.; Guillaumin, M.; and Van~Gool, L. 2014.
\newblock Food-101--mining discriminative components with random forests.
\newblock In \emph{Computer Vision--ECCV 2014: 13th European Conference, Zurich, Switzerland, September 6-12, 2014, Proceedings, Part VI 13}, 446--461. Springer.

\bibitem[{Brown et~al.(2020)Brown, Mann, Ryder, Subbiah, Kaplan, Dhariwal, Neelakantan, Shyam, Sastry, Askell et~al.}]{gpt}
Brown, T.; Mann, B.; Ryder, N.; Subbiah, M.; Kaplan, J.~D.; Dhariwal, P.; Neelakantan, A.; Shyam, P.; Sastry, G.; Askell, A.; et~al. 2020.
\newblock Language models are few-shot learners.
\newblock \emph{Advances in neural information processing systems}, 33: 1877--1901.

\bibitem[{Cimpoi et~al.(2014)Cimpoi, Maji, Kokkinos, Mohamed, and Vedaldi}]{dtd}
Cimpoi, M.; Maji, S.; Kokkinos, I.; Mohamed, S.; and Vedaldi, A. 2014.
\newblock Describing textures in the wild.
\newblock In \emph{Proceedings of the IEEE conference on computer vision and pattern recognition}, 3606--3613.

\bibitem[{Deng et~al.(2009)Deng, Dong, Socher, Li, Li, and Fei-Fei}]{imagenet}
Deng, J.; Dong, W.; Socher, R.; Li, L.-J.; Li, K.; and Fei-Fei, L. 2009.
\newblock Imagenet: A large-scale hierarchical image database.
\newblock In \emph{2009 IEEE conference on computer vision and pattern recognition}, 248--255. Ieee.

\bibitem[{Ding et~al.(2024)Ding, Gao, Dong, Han, Wang, Zhou, He, and Gong}]{lpt}
Ding, C.; Gao, X.; Dong, S.; Han, J.; Wang, Q.; Zhou, Z.; He, Y.; and Gong, Y. 2024.
\newblock LPT: Less-overfitting Prompt Tuning for Vision-Language Model.
\newblock \emph{arXiv preprint arXiv:2410.10247}.

\bibitem[{Ding et~al.(2025{\natexlab{a}})Ding, Gao, Dong, He, Wang, Song, Kot, and Gong}]{soba}
Ding, C.; Gao, X.; Dong, S.; He, Y.; Wang, Q.; Song, X.; Kot, A.; and Gong, Y. 2025{\natexlab{a}}.
\newblock Space rotation with basis transformation for training-free test-time adaptation.
\newblock \emph{arXiv preprint arXiv:2502.19946}.

\bibitem[{Ding et~al.(2026)Ding, Han, Dong, Gao, Wang, Xiu, Ke, Gong, and Nakayama}]{rada}
Ding, C.; Han, J.; Dong, S.; Gao, X.; Wang, Q.; Xiu, L.; Ke, W.; Gong, Y.; and Nakayama, H. 2026.
\newblock Sustaining Cross-Modal Dependency for Generalizable Vision-Language Model Tuning.
\newblock In \emph{Findings of the Association for Computational Linguistics: EMNLP 2026}, 4067--4095.

\bibitem[{Ding et~al.(2025{\natexlab{b}})Ding, Li, Dong, Gao, He, and Gong}]{sulora}
Ding, C.; Li, J.; Dong, S.; Gao, X.; He, Y.; and Gong, Y. 2025{\natexlab{b}}.
\newblock Sulora: Subspace low-rank adaptation for parameter-efficient fine-tuning.
\newblock In \emph{Findings of the Association for Computational Linguistics: ACL 2025}, 5334--5349.

\bibitem[{Dong et~al.(2025)Dong, Ding, Li, Han, Wang, He, and Gong}]{afa}
Dong, S.; Ding, C.; Li, J.; Han, J.; Wang, Q.; He, Y.; and Gong, Y. 2025.
\newblock Beyond clip generalization: Against forward\&backward forgetting adapter for continual learning of vision-language models.
\newblock \emph{arXiv preprint arXiv:2505.07690}.

\bibitem[{Du, Xiu, and Tanaka-Ishii(2024)}]{xiu2}
Du, X.; Xiu, L.; and Tanaka-Ishii, K. 2024.
\newblock Bottleneck-minimal indexing for generative document retrieval.
\newblock \emph{arXiv preprint arXiv:2405.10974}.

\bibitem[{Farina et~al.(2025)Farina, Mancini, Iacca, and Ricci}]{2sfs}
Farina, M.; Mancini, M.; Iacca, G.; and Ricci, E. 2025.
\newblock Rethinking few-shot adaptation of vision-language models in two stages.
\newblock In \emph{Proceedings of the IEEE/CVF Conference on Computer Vision and Pattern Recognition}, 29989--29998.

\bibitem[{Fei-Fei, Fergus, and Perona(2004)}]{caltech101}
Fei-Fei, L.; Fergus, R.; and Perona, P. 2004.
\newblock Learning generative visual models from few training examples: An incremental bayesian approach tested on 101 object categories.
\newblock In \emph{2004 conference on computer vision and pattern recognition workshop}, 178--178. IEEE.

\bibitem[{Han et~al.(2026{\natexlab{a}})Han, Ding, Dong, Gao, Wang, He, and Gong}]{mstta}
Han, J.; Ding, C.; Dong, S.; Gao, X.; Wang, Q.; He, Y.; and Gong, Y. 2026{\natexlab{a}}.
\newblock Unleashing the potential of all test samples: Mean-shift guided test-time adaptation.
\newblock \emph{IEEE Transactions on Circuits and Systems for Video Technology}.

\bibitem[{Han et~al.(2026{\natexlab{b}})Han, Ding, He, Wang, Wang, Dong, and Gong}]{algcd}
Han, J.; Ding, C.; He, Y.; Wang, Q.; Wang, S.; Dong, S.; and Gong, Y. 2026{\natexlab{b}}.
\newblock Learning Like Humans: Analogical Concept Learning for Generalized Category Discovery.
\newblock In \emph{Proceedings of the IEEE/CVF Conference on Computer Vision and Pattern Recognition}, 28734--28743.

\bibitem[{Helber et~al.(2019)Helber, Bischke, Dengel, and Borth}]{eurosat}
Helber, P.; Bischke, B.; Dengel, A.; and Borth, D. 2019.
\newblock Eurosat: A novel dataset and deep learning benchmark for land use and land cover classification.
\newblock \emph{IEEE Journal of Selected Topics in Applied Earth Observations and Remote Sensing}, 12(7): 2217--2226.

\bibitem[{Hendrycks et~al.(2021{\natexlab{a}})Hendrycks, Basart, Mu, Kadavath, Wang, Dorundo, Desai, Zhu, Parajuli, Guo et~al.}]{imagenetr}
Hendrycks, D.; Basart, S.; Mu, N.; Kadavath, S.; Wang, F.; Dorundo, E.; Desai, R.; Zhu, T.; Parajuli, S.; Guo, M.; et~al. 2021{\natexlab{a}}.
\newblock The many faces of robustness: A critical analysis of out-of-distribution generalization.
\newblock In \emph{Proceedings of the IEEE/CVF international conference on computer vision}, 8340--8349.

\bibitem[{Hendrycks et~al.(2021{\natexlab{b}})Hendrycks, Zhao, Basart, Steinhardt, and Song}]{imageneta}
Hendrycks, D.; Zhao, K.; Basart, S.; Steinhardt, J.; and Song, D. 2021{\natexlab{b}}.
\newblock Natural adversarial examples.
\newblock In \emph{Proceedings of the IEEE/CVF conference on computer vision and pattern recognition}, 15262--15271.

\bibitem[{Karmanov et~al.(2024)Karmanov, Guan, Lu, El~Saddik, and Xing}]{tda}
Karmanov, A.; Guan, D.; Lu, S.; El~Saddik, A.; and Xing, E. 2024.
\newblock Efficient Test-Time Adaptation of Vision-Language Models.
\newblock In \emph{Proceedings of the IEEE/CVF Conference on Computer Vision and Pattern Recognition}, 14162--14171.

\bibitem[{Khattak et~al.(2023{\natexlab{a}})Khattak, Rasheed, Maaz, Khan, and Khan}]{maple}
Khattak, M.~U.; Rasheed, H.; Maaz, M.; Khan, S.; and Khan, F.~S. 2023{\natexlab{a}}.
\newblock Maple: Multi-modal prompt learning.
\newblock In \emph{Proceedings of the IEEE/CVF Conference on Computer Vision and Pattern Recognition}, 19113--19122.

\bibitem[{Khattak et~al.(2023{\natexlab{b}})Khattak, Wasim, Naseer, Khan, Yang, and Khan}]{promptsrc}
Khattak, M.~U.; Wasim, S.~T.; Naseer, M.; Khan, S.; Yang, M.-H.; and Khan, F.~S. 2023{\natexlab{b}}.
\newblock Self-regulating prompts: Foundational model adaptation without forgetting.
\newblock In \emph{Proceedings of the IEEE/CVF international conference on computer vision}, 15190--15200.

\bibitem[{Krause et~al.(2013)Krause, Stark, Deng, and Fei-Fei}]{cars}
Krause, J.; Stark, M.; Deng, J.; and Fei-Fei, L. 2013.
\newblock 3d object representations for fine-grained categorization.
\newblock In \emph{Proceedings of the IEEE international conference on computer vision workshops}, 554--561.

\bibitem[{Li et~al.(2023)Li, Li, Savarese, and Hoi}]{blip2}
Li, J.; Li, D.; Savarese, S.; and Hoi, S. 2023.
\newblock Blip-2: Bootstrapping language-image pre-training with frozen image encoders and large language models.
\newblock In \emph{International conference on machine learning}, 19730--19742. PMLR.

\bibitem[{Li et~al.(2022)Li, Li, Xiong, and Hoi}]{BLIP}
Li, J.; Li, D.; Xiong, C.; and Hoi, S. 2022.
\newblock Blip: Bootstrapping language-image pre-training for unified vision-language understanding and generation.
\newblock In \emph{International conference on machine learning}, 12888--12900. PMLR.

\bibitem[{Li et~al.(2026)Li, Wan, Dong, Ding, Wang, Ma, and Gong}]{grpo-vln}
Li, J.; Wan, C.; Dong, S.; Ding, C.; Wang, Q.; Ma, Z.; and Gong, Y. 2026.
\newblock Trajectory-diversity-driven robust vision-and-language navigation.
\newblock \emph{arXiv preprint arXiv:2603.15370}.

\bibitem[{Lin et~al.(2026)Lin, Li, Guo, Wang, and Huang}]{rmadapter}
Lin, X.; Li, W.; Guo, S.; Wang, L.; and Huang, D. 2026.
\newblock Rmadapter: Reconstruction-based multi-modal adapter for vision-language models.
\newblock In \emph{Proceedings of the AAAI Conference on Artificial Intelligence}, volume~40, 23594--23602.

\bibitem[{Liu et~al.(2024)Liu, Feng, Xue, Wang, Wu, Lu, Zhao, Deng, Zhang, Ruan et~al.}]{deepseek}
Liu, A.; Feng, B.; Xue, B.; Wang, B.; Wu, B.; Lu, C.; Zhao, C.; Deng, C.; Zhang, C.; Ruan, C.; et~al. 2024.
\newblock Deepseek-v3 technical report.
\newblock \emph{arXiv preprint arXiv:2412.19437}.

\bibitem[{Ly et~al.(2017)Ly, Marsman, Verhagen, Grasman, and Wagenmakers}]{fisher}
Ly, A.; Marsman, M.; Verhagen, J.; Grasman, R.~P.; and Wagenmakers, E.-J. 2017.
\newblock A tutorial on Fisher information.
\newblock \emph{Journal of Mathematical Psychology}, 80: 40--55.

\bibitem[{Maji et~al.(2013)Maji, Rahtu, Kannala, Blaschko, and Vedaldi}]{aircraft}
Maji, S.; Rahtu, E.; Kannala, J.; Blaschko, M.; and Vedaldi, A. 2013.
\newblock Fine-grained visual classification of aircraft.
\newblock \emph{arXiv preprint arXiv:1306.5151}.

\bibitem[{Nilsback and Zisserman(2008)}]{flowers}
Nilsback, M.-E.; and Zisserman, A. 2008.
\newblock Automated flower classification over a large number of classes.
\newblock In \emph{2008 Sixth Indian conference on computer vision, graphics \& image processing}, 722--729. IEEE.

\bibitem[{Park, Han, and Moon(2026)}]{prolog}
Park, J.; Han, D.-J.; and Moon, J. 2026.
\newblock ProLoG: Hybrid Prompt and LoRA Based Adaptation of Vision-Language Models for OOD Generalization.
\newblock In \emph{Proceedings of the AAAI Conference on Artificial Intelligence}, volume~40, 24782--24791.

\bibitem[{Parkhi et~al.(2012)Parkhi, Vedaldi, Zisserman, and Jawahar}]{pets}
Parkhi, O.~M.; Vedaldi, A.; Zisserman, A.; and Jawahar, C. 2012.
\newblock Cats and dogs.
\newblock In \emph{2012 IEEE conference on computer vision and pattern recognition}, 3498--3505. IEEE.

\bibitem[{Perez et~al.(2018)Perez, Strub, De~Vries, Dumoulin, and Courville}]{film}
Perez, E.; Strub, F.; De~Vries, H.; Dumoulin, V.; and Courville, A. 2018.
\newblock Film: Visual reasoning with a general conditioning layer.
\newblock In \emph{Proceedings of the AAAI conference on artificial intelligence}, volume~32.

\bibitem[{Pratt et~al.(2023)Pratt, Covert, Liu, and Farhadi}]{cupl}
Pratt, S.; Covert, I.; Liu, R.; and Farhadi, A. 2023.
\newblock What does a platypus look like? generating customized prompts for zero-shot image classification.
\newblock In \emph{Proceedings of the IEEE/CVF international conference on computer vision}, 15691--15701.

\bibitem[{Radford et~al.(2021)Radford, Kim, Hallacy, Ramesh, Goh, Agarwal, Sastry, Askell, Mishkin, Clark et~al.}]{clip}
Radford, A.; Kim, J.~W.; Hallacy, C.; Ramesh, A.; Goh, G.; Agarwal, S.; Sastry, G.; Askell, A.; Mishkin, P.; Clark, J.; et~al. 2021.
\newblock Learning transferable visual models from natural language supervision.
\newblock In \emph{International conference on machine learning}, 8748--8763. PMLR.

\bibitem[{Recht et~al.(2019)Recht, Roelofs, Schmidt, and Shankar}]{imagenetv2}
Recht, B.; Roelofs, R.; Schmidt, L.; and Shankar, V. 2019.
\newblock Do imagenet classifiers generalize to imagenet?
\newblock In \emph{International conference on machine learning}, 5389--5400. PMLR.

\bibitem[{Soomro, Zamir, and Shah(2012)}]{ucf101}
Soomro, K.; Zamir, A.~R.; and Shah, M. 2012.
\newblock A dataset of 101 human action classes from videos in the wild.
\newblock \emph{Center for Research in Computer Vision}, 2(11): 1--7.

\bibitem[{Touvron et~al.(2023)Touvron, Lavril, Izacard, Martinet, Lachaux, Lacroix, Rozi{\`e}re, Goyal, Hambro, Azhar et~al.}]{touvron2023llama}
Touvron, H.; Lavril, T.; Izacard, G.; Martinet, X.; Lachaux, M.-A.; Lacroix, T.; Rozi{\`e}re, B.; Goyal, N.; Hambro, E.; Azhar, F.; et~al. 2023.
\newblock Llama: Open and efficient foundation language models.
\newblock \emph{arXiv preprint arXiv:2302.13971}.

\bibitem[{Wang et~al.(2019)Wang, Ge, Lipton, and Xing}]{imagenetsk}
Wang, H.; Ge, S.; Lipton, Z.; and Xing, E.~P. 2019.
\newblock Learning robust global representations by penalizing local predictive power.
\newblock \emph{Advances in Neural Information Processing Systems}, 32.

\bibitem[{Wang et~al.(2024)Wang, Jiang, Cheng, Li, and Zhao}]{hpt}
Wang, Y.; Jiang, X.; Cheng, D.; Li, D.; and Zhao, C. 2024.
\newblock Learning hierarchical prompt with structured linguistic knowledge for vision-language models.
\newblock In \emph{Proceedings of the AAAI conference on artificial intelligence}, volume~38, 5749--5757.

\bibitem[{Xiao et~al.(2010)Xiao, Hays, Ehinger, Oliva, and Torralba}]{sun397}
Xiao, J.; Hays, J.; Ehinger, K.~A.; Oliva, A.; and Torralba, A. 2010.
\newblock Sun database: Large-scale scene recognition from abbey to zoo.
\newblock In \emph{2010 IEEE computer society conference on computer vision and pattern recognition}, 3485--3492. IEEE.

\bibitem[{Xiu, Luo, and Nakayama(2026)}]{xiu1}
Xiu, L.; Luo, X.; and Nakayama, H. 2026.
\newblock A Comprehensive Information-Decomposition Analysis of Large Vision-Language Models.
\newblock In \emph{The Fourteenth International Conference on Learning Representations}.

\bibitem[{Yang et~al.(2024)Yang, Zhang, Wang, and Xie}]{mma}
Yang, L.; Zhang, R.-Y.; Wang, Y.; and Xie, X. 2024.
\newblock Mma: Multi-modal adapter for vision-language models.
\newblock In \emph{Proceedings of the IEEE/CVF conference on computer vision and pattern recognition}, 23826--23837.

\bibitem[{Yang, Ko, and Yun(2024)}]{apex}
Yang, Y.; Ko, J.; and Yun, S.-Y. 2024.
\newblock Towards difficulty-agnostic efficient transfer learning for vision-language models.
\newblock In \emph{Proceedings of the 2024 Conference on Empirical Methods in Natural Language Processing}, 2066--2085.

\bibitem[{Yao, Zhang, and Xu(2023)}]{kgcoop}
Yao, H.; Zhang, R.; and Xu, C. 2023.
\newblock Visual-language prompt tuning with knowledge-guided context optimization.
\newblock In \emph{Proceedings of the IEEE/CVF conference on computer vision and pattern recognition}, 6757--6767.

\bibitem[{Yao, Zhang, and Xu(2024)}]{tcp}
Yao, H.; Zhang, R.; and Xu, C. 2024.
\newblock Tcp: Textual-based class-aware prompt tuning for visual-language model.
\newblock In \emph{Proceedings of the IEEE/CVF Conference on Computer Vision and Pattern Recognition}, 23438--23448.

\bibitem[{Yao et~al.(2021)Yao, Huang, Hou, Lu, Niu, Xu, Liang, Li, Jiang, and Xu}]{filip}
Yao, L.; Huang, R.; Hou, L.; Lu, G.; Niu, M.; Xu, H.; Liang, X.; Li, Z.; Jiang, X.; and Xu, C. 2021.
\newblock Filip: Fine-grained interactive language-image pre-training.
\newblock \emph{arXiv preprint arXiv:2111.07783}.

\bibitem[{Yuksekgonul et~al.(2023)Yuksekgonul, Bianchi, Kalluri, Jurafsky, Zou et~al.}]{when_why}
Yuksekgonul, M.; Bianchi, F.; Kalluri, P.; Jurafsky, D.; Zou, J.; et~al. 2023.
\newblock WHEN AND WHY VISION-LANGUAGE MODELS BEHAVE LIKE BAGS-OF-WORDS, AND WHAT TO DO ABOUT IT?
\newblock In \emph{11th International Conference on Learning Representations, ICLR 2023}. International Conference on Learning Representations, ICLR.

\bibitem[{Zhou, Yang, and Loy(2022)}]{cocoop}
Zhou, K.; Yang, J.; and Loy, C.~C. 2022.
\newblock Conditional prompt learning for vision-language models.
\newblock In \emph{Proceedings of the IEEE/CVF conference on computer vision and pattern recognition}, 16816--16825.

\bibitem[{Zhou et~al.(2022)Zhou, Yang, Loy, and Liu}]{coop}
Zhou, K.; Yang, J.; Loy, C.~C.; and Liu, Z. 2022.
\newblock Learning to prompt for vision-language models.
\newblock \emph{International Journal of Computer Vision}, 130(9): 2337--2348.

\bibitem[{Zhou et~al.(2025{\natexlab{a}})Zhou, Ye, Li, Li, Zhu, Deng, Liu, and Lei}]{bca}
Zhou, L.; Ye, M.; Li, S.; Li, N.; Zhu, X.; Deng, L.; Liu, H.; and Lei, Z. 2025{\natexlab{a}}.
\newblock Bayesian test-time adaptation for vision-language models.
\newblock In \emph{Proceedings of the Computer Vision and Pattern Recognition Conference}, 29999--30009.

\bibitem[{Zhou et~al.(2025{\natexlab{b}})Zhou, Dong, Ding, Gao, He, and Gong}]{zzd}
Zhou, Z.; Dong, S.; Ding, C.; Gao, X.; He, Y.; and Gong, Y. 2025{\natexlab{b}}.
\newblock Diversity covariance-aware prompt learning for vision-language models.
\newblock \emph{Pattern Recognition}, 112806.

\end{thebibliography}


\clearpage
\appendix

\section{Additional Experimental Details}
\label{sec:appendix_exp_details}

\subsection{Implementation Details}
\label{sec:appendix_impl}
Unless otherwise specified, all experiments adopt the frozen CLIP ViT-B/16 backbone ($D=512$) and are optimized with \texttt{AdamW} under a cosine learning-rate schedule with a one-epoch constant warmup (warmup learning rate $10^{-5}$). Mixed-precision (AMP) training is used throughout. The CLIP encoders, the multimodal memory, and the retrieval structure remain frozen; the only trainable parameters are the $4D=2{,}048$ channel-wise calibration vectors $(\boldsymbol\gamma_v,\boldsymbol\beta_v,\boldsymbol\gamma_t,\boldsymbol\beta_t)$, initialized to the identity mapping ($\boldsymbol\gamma$ to ones and $\boldsymbol\beta$ to zeros).

For the retrieval component, the memory keys are partitioned offline into $G=10$ groups by K-means, and the coarse stage retains the top $R=2$ groups before the fine-grained top-$K$ selection. Following the sensitivity analysis in the main paper, we set the calibration bound $\alpha=0.7$ and the retrieval size $K=4$ by default, and \textbf{the same default configuration is shared across all benchmarks without benchmark-specific tuning}. Visual prototypes are computed from the labeled few-shot training images of each base class, whereas classes without labeled images (novel classes, as well as all classes of unseen target datasets) use text-only keys, as defined in Eq.~\eqref{eq:memory_key}. All experiments are conducted on a single NVIDIA GeForce RTX 4090 GPU, and we report averages over three random seeds $\{1,2,3\}$.

For \textit{\textbf{Base-to-Novel Generalization}}, the model is trained with a batch size of $4$ for $10$ epochs using an initial learning rate of $0.001$ and $k=16$ shots per base class; on ImageNet, we use a batch size of $32$ for $5$ epochs.

For \textit{\textbf{Cross-Dataset Transfer}} and \textit{\textbf{Domain Generalization}}, we follow a lightweight adaptation setting: the model is trained on ImageNet with $16$ shots per class using a batch size of $32$ for a single epoch with a learning rate of $0.001$, and is then directly evaluated on the target datasets without any further fine-tuning. For each target label space, only the frozen memory and the retrieval index are reconstructed offline from class descriptions, while the calibration parameters learned on ImageNet are transferred unchanged.

For \textit{\textbf{Few-Shot Learning}}, the model is trained with a batch size of $32$ for $100$ epochs using a learning rate of $0.002$ under $\{1,2,4,8,16\}$-shot settings.


\begin{table}[t]
\centering
\small
\setlength{\tabcolsep}{14pt}
\begin{tabular}{lrr}
\toprule
\textbf{Dataset} & \textbf{Classes} & \textbf{Test Size} \\
\midrule
ImageNet        & 1,000 & 50,000 \\
Caltech101      & 101   & 2,465  \\
OxfordPets      & 37    & 3,669  \\
StanfordCars    & 196   & 8,041  \\
Flowers102      & 102   & 2,463  \\
Food101         & 101   & 30,300 \\
FGVC Aircraft   & 100   & 3,333  \\
SUN397          & 397   & 19,850 \\
DTD             & 47    & 1,692  \\
EuroSAT         & 10    & 8,100  \\
UCF101          & 101   & 3,783  \\
\midrule
ImageNet-V2     & 1,000 & 10,000 \\
ImageNet-Sketch & 1,000 & 50,000 \\
ImageNet-A      & 200   & 7,500  \\
ImageNet-R      & 200   & 30,000 \\
\bottomrule
\end{tabular}
\caption{\textbf{Statistics of the datasets used in our experiments.} The last four rows are the ImageNet variants used in the domain generalization benchmark.}
\label{tab:datasets}
\end{table}


\subsection{Dataset Statistics}
The statistics of all datasets used in our experiments, including the number of classes and the test-set sizes, are summarized in Table~\ref{tab:datasets}.

\subsection{Benchmark Protocols}
\paragraph{Base-to-Novel Generalization.}
Each dataset is split into disjoint base and novel classes. The model is trained exclusively on the base classes and evaluated on both, assessing task adaptation and zero-shot generalization simultaneously. We evaluate on 11 diverse image classification datasets: ImageNet~\cite{imagenet}, Caltech101~\cite{caltech101}, OxfordPets~\cite{pets}, StanfordCars~\cite{cars}, Flowers102~\cite{flowers}, Food101~\cite{food101}, FGVC Aircraft~\cite{aircraft}, SUN397~\cite{sun397}, UCF101~\cite{ucf101}, DTD~\cite{dtd}, and EuroSAT~\cite{eurosat}. Metrics are (i) top-1 accuracy on base classes, (ii) top-1 accuracy on novel classes, and (iii) their harmonic mean (HM).

\paragraph{Cross-Dataset Transfer.}
The model is trained on all 1{,}000 ImageNet classes in a few-shot manner and directly evaluated on the other 10 datasets without further fine-tuning, measuring cross-dataset generalization under domain shift.

\paragraph{Domain Generalization.}
The model is trained on ImageNet and evaluated on four out-of-distribution variants: ImageNet-V2~\cite{imagenetv2}, ImageNet-Sketch~\cite{imagenetsk}, ImageNet-A~\cite{imageneta}, and ImageNet-R~\cite{imagenetr}.

\paragraph{Few-Shot Learning.}
The model is trained with $\{1,2,4,8,16\}$ labeled examples per class and evaluated on the full test sets, assessing data efficiency in low-resource scenarios.

\subsection{Compared Methods}
\label{sec:supp_baselines}
In the \textbf{Base-to-Novel Generalization} setting, we compare against zero-shot CLIP~\cite{clip} with hand-crafted prompts as the reference baseline, CoOp~\cite{coop} and CoCoOp~\cite{cocoop} as classical prompt-learning baselines, MaPLe~\cite{maple}, PromptSRC~\cite{promptsrc}, MMA~\cite{mma}, and APEX~\cite{apex} as representative modern improvements, and 2SFS~\cite{2sfs}, RMAdapter~\cite{rmadapter}, HPT~\cite{hpt}, and ProLoG~\cite{prolog} as recent strong-performing methods.

For the \textbf{Cross-Dataset Transfer} setting, we evaluate against the same family of methods. Since 2SFS does not report results on this benchmark, we additionally include TCP~\cite{tcp} for a comprehensive comparison.

In the \textbf{Domain Generalization} setting, we compare against CLIP, CoOp, MaPLe, PromptSRC, MMA, APEX, RMAdapter, ProLoG, and HPT; 2SFS and TCP are excluded as they do not report results under this setting.

For the \textbf{Few-Shot Learning} setting, we compare against CoOp, CoCoOp, MaPLe, MMA, and 2SFS, which provide publicly reported few-shot results across all 11 datasets; APEX, RMAdapter, HPT, and ProLoG are excluded since their few-shot results are not reported in the original papers.

\subsection{Semantic Description Generation}
\label{sec:appendix_desc}
For each class, we obtain multi-perspective textual descriptions following CuPL~\cite{cupl}: GPT-3~\cite{gpt} is queried with dataset-specific prompt templates that cover visual appearance, attributes, and contextual cues. The templates for each dataset are listed in Table~\ref{tab:prompt}. The number of descriptions per class $M$ follows the released CuPL prompt sets and varies across datasets. All descriptions of a class are encoded by the frozen CLIP text encoder and averaged into a single normalized textual value (Eq.~\eqref{eq:text_memory}), so the memory stores one entry per class rather than one entry per description; classes without available descriptions fall back to the hand-crafted template. The description sets are generated once offline and reused across all benchmarks, training runs, and seeds. For cross-dataset and domain-generalization targets, the same procedure instantiates the memory over each target label space from class names alone, without accessing any target images.


\begin{table*}[t]
\centering
\small
\renewcommand{\arraystretch}{1.15}
\begin{tabular}{@{}l p{0.78\textwidth}@{}}
\toprule
\textbf{Dataset} & \textbf{Prompt Templates} \\
\midrule
ImageNet & ``Describe a photo of \{\} \{\}'', ``Describe what \{\} \{\} looks like'', ``How can you identify \{\} \{\}?'', ``What does \{\} \{\} look like?'', ``Describe a photo of \{\} \{\} with distinctive visual features'', ``A caption of an image of \{\} \{\}:'', ``Describe the shapes and structures of \{\} \{\}'', ``Describe the color and patterns of \{\} \{\}'', ``Describe the overall appearance of \{\} \{\}'' \\
Caltech101 & ``Describe what \{\} \{\} looks like.'', ``What does \{\} \{\} look like.'', ``Describe the shapes and structures of \{\} \{\}'', ``Describe the color and patterns of \{\} \{\}'' \\
OxfordPets & ``Describe what \{\} \{\} pet looks like'', ``Visually describe \{\} \{\}, a type of pet'' \\
StanfordCars & ``How can you identify \{\} \{\}'', ``Description of \{\} \{\}, a type of car'', ``A caption of a photo of \{\} \{\}:'', ``What are the primary characteristics of \{\} \{\}?'', ``Description of the exterior of \{\} \{\}'', ``What are the identifying characteristics of \{\} \{\}, a type of car?'', ``Describe an image of \{\} \{\}'', ``What does \{\} \{\} look like?'', ``Describe what \{\} \{\}, a type of car, looks like'' \\
Flowers102 & ``What does \{\} \{\} flower look like'', ``Describe the appearance of \{\} \{\}'', ``A caption of an image of \{\} \{\}'', ``Visually describe \{\} \{\}, a type of flower'' \\
Food101 & ``Visually describe \{\} \{\}'', ``Describe what \{\} \{\} looks like'', ``Describe a photo of \{\} \{\} with distinctive visual features'', ``How can you tell that the food in a photo is \{\} \{\}?'' \\
FGVC Aircraft & ``Describe \{\} \{\} aircraft'' \\
SUN397 & ``Describe what \{\} \{\} looks like'', ``How can you identify \{\} \{\}?'', ``Describe a photo of \{\} \{\} with distinctive visual features'' \\
DTD & ``What does \{\} \{\} material look like? Please explain the characteristics and provide examples of where it is typically found.'', ``What does \{\} \{\} surface look like? \ldots'', ``What does \{\} \{\} texture look like? \ldots'', ``What does \{\} \{\} object look like? \ldots'', ``What does \{\} \{\} thing look like? \ldots'', ``What does \{\} \{\} pattern look like? \ldots'' (each followed by the same request for characteristics and typical locations) \\
EuroSAT & ``Describe a satellite image of \{\} \{\}'', ``Describe an aerial view of \{\} \{\}'', ``What does \{\} \{\} look like from a satellite perspective?'', ``Describe the land use type \{\} \{\} in a remote sensing image'', ``How can you identify \{\} \{\} in a satellite image?'', ``Describe the visual characteristics of \{\} \{\} in remote sensing imagery'' \\
UCF101 & ``What does a person doing \{\} look like'', ``Describe the process of \{\}'', ``How does a person \{\}'' \\
ImageNet-R & ``Describe an art drawing of \{\} \{\}'', ``Describe artwork showing \{\} \{\}'', ``Describe a cartoon \{\} \{\}'', ``Describe an origami of \{\} \{\}'', ``Describe a deviant art photo depicting \{\} \{\}'', ``Describe an embroidery of \{\} \{\}'', ``Describe a graffiti art showing \{\} \{\}'', ``Describe a painting of \{\} \{\}'', ``Describe a sculpture of \{\} \{\}'', ``Describe a black and white sketch of \{\} \{\}'', ``Describe a toy \{\} \{\}'', ``Describe a videogame of \{\} \{\}'' \\
\bottomrule
\end{tabular}
\caption{\textbf{Prompt templates used to query the LLM for class descriptions on each dataset.} ``\{\}'' denotes the placeholder for the class name and its article/attribute, following CuPL.}
\label{tab:prompt}
\end{table*}


\section{Details of the Fisher Diagnostic Protocol}
\label{sec:appendix_fisher}
\begin{figure}[t]
\centerline{\includegraphics[width=1\linewidth]{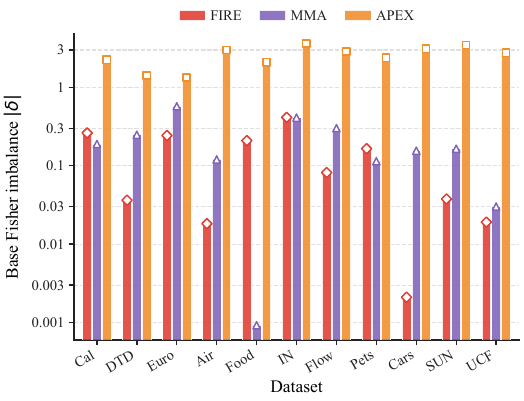}}
\caption{\textbf{Dataset-wise Fisher imbalance $|\delta|$ on base classes} (log scale), complementing the novel-split results in Fig.~\ref{fig:head}(a). All statistics follow the same diagnostic protocol and are averaged over three seeds.}
\label{fig:fisher_base}
\end{figure}

This section documents the exact protocol used to produce the modality imbalance statistics in Fig.~\ref{fig:head}, complementing the definitions in Eq.~\eqref{eq:modality_fisher} and Eq.~\eqref{eq:fisher_imbalance}. In addition, Fig.~\ref{fig:fisher_base} reports the dataset-wise imbalance on the base split, complementing the novel-split results in Fig.~\ref{fig:head}(a).

\textbf{The Fisher statistics are computed strictly for post-hoc diagnostic purposes.} They are neither used as an optimization objective nor employed to guide architectural choices, hyperparameter tuning, or early-stopping decisions. In particular, the diagnostics evaluated on novel classes are computed only after training has finished, so no information from the novel distribution leaks into the training process, in accordance with the zero-shot evaluation protocol.

\paragraph{Pathway Parameters and Loss.}
For each analyzed method, $\boldsymbol\phi_v$ and $\boldsymbol\phi_t$ collect that method's own trainable parameters on the visual and textual pathways, so the statistic always refers to the parameters the method actually optimizes; for FIRE, these are $(\boldsymbol\gamma_v,\boldsymbol\beta_v)$ and $(\boldsymbol\gamma_t,\boldsymbol\beta_t)$. The per-sample loss $\ell_i$ is the cross-entropy computed from the \emph{deployed} logits of the method under analysis, i.e., exactly the predictions used at test time, rather than any surrogate objective.

\paragraph{Sampling and Numerical Protocol.}
For every dataset and split, the diagnostic set consists of $512$ test images drawn with a shuffled loader under a fixed random seed; we deliberately avoid taking the first samples in loader order, which would cover only a few classes due to the class-ordered arrangement of test sets. Gradients are computed \emph{per sample} and squared before averaging, since the square of a mini-batch gradient is not equal to the mean of squared per-sample gradients. All computations are performed in full precision (fp32), as squared per-sample gradients underflow in fp16. Models are evaluated in inference mode with all frozen components under \texttt{no\_grad}, and no parameters are updated at any point. The base and novel splits of each dataset are analyzed separately, and all statistics are averaged over the three training seeds $\{1,2,3\}$ (one trained checkpoint per seed). The constant $\epsilon$ in Eq.~\eqref{eq:fisher_imbalance} is a small positive value used solely for numerical stability.

\paragraph{Comparability Considerations.}
Because different methods place trainable parameters at different locations and scales, raw Fisher traces are not directly comparable across methods. We therefore report the parameter-normalized mean $\overline{\mathcal F}_m$, which measures average gradient energy per pathway parameter, and base our cross-method observations on the signed log-ratio $\delta$: its magnitude $|\delta|$ characterizes within-method pathway asymmetry, and the base-to-novel change $\Delta|\delta|$ characterizes how this asymmetry evolves under category shift. Absolute trace values are never compared across methods.

\section{Additional Experimental Results}
\label{sec:appendix_exp_results}

\subsection{Full Base-to-Novel Results}
\label{sec:more_b2n}
Table~\ref{tab:b2n_all} reports the complete per-dataset comparison on the Base-to-Novel benchmark with the ViT-B/16 backbone. FIRE achieves the best HM on \textbf{7 of the 11 datasets}, while attaining both the highest average base accuracy and the highest average novel accuracy among all compared methods. The largest margins appear on datasets with substantial distribution shifts or fine-grained structures: on EuroSAT, the HM of FIRE exceeds the strongest baseline by \textbf{5.67\%} (91.55\% vs.\ 85.88\% for APEX); on FGVC Aircraft by \textbf{1.86\%} (42.49\% vs.\ 40.63\% for 2SFS); and on UCF101 by \textbf{0.99\%} (84.62\% vs.\ 83.63\% for RMAdapter). On the remaining four datasets (Flowers102, OxfordPets, Food101, and DTD), FIRE stays within 0.02\%, 0.11\%, 0.16\%, and 0.99\% of the best method, respectively.

This distribution of gains is consistent with the design of FIRE: where the retrieved semantic evidence agrees with the visual query, the bounded consistency-guided calibration converts external semantics into novel-class improvements; where the evidence is less reliable, the prediction remains anchored to the frozen CLIP output, so performance never degrades far from the pretrained behavior. Selective retrieval with bounded correction therefore yields balanced improvements on both base and novel classes instead of trading one for the other.

\begin{table*}[t]
\centering

\resizebox{\textwidth}{!}{

\begin{tabular}[t]{l cc|c}
\multicolumn{4}{c}{\textbf{Average across datasets}} \\
\toprule
Method & Base & Novel & HM \\
\midrule
CLIP & 69.34 & 74.22 & 71.70 \\
CoOp & 82.69 & 63.22 & 71.66 \\
CoCoOp & 80.47 & 71.69 & 75.83 \\
MaPLe & 82.28 & 75.14 & 78.55 \\
PromptSRC & 84.26 & 76.10 & 79.97 \\
MMA & 83.20 & 76.80 & 79.87 \\
APEX & 83.99 & 76.76 & 80.04 \\
2SFS & \underline{85.55} & 75.48 & 80.20 \\
RMAdapter & 84.52 & \underline{77.36} & 80.62 \\
HPT & 84.32 & 76.86 & 80.23 \\
ProLoG & 84.77 & 76.89 & \underline{80.64} \\
\textbf{FIRE (ours)} & \textbf{85.92} & \textbf{78.12} & \textbf{81.68} \\
95\% confidence interval & $\pm$0.17 & $\pm$0.30 & $\pm$0.14 \\
\bottomrule
\end{tabular}
\hfill
\begin{tabular}[t]{l cc|c}
\multicolumn{4}{c}{\textbf{ImageNet}} \\
\toprule
Method & Base & Novel & HM \\
\midrule
CLIP & 72.43 & 68.14 & 70.22 \\
CoOp & 76.47 & 67.88 & 71.92 \\
CoCoOp & 75.98 & 70.43 & 73.10 \\
MaPLe & 76.66 & 70.54 & 73.47 \\
PromptSRC & 77.60 & 70.73 & 74.01 \\
MMA & 77.31 & 71.00 & 74.02 \\
APEX & 77.12 & 71.10 & 73.99 \\
2SFS & 77.71 & 70.99 & 74.20 \\
RMAdapter & 77.87 & \textbf{71.50} & \underline{74.52} \\
HPT & 77.95 & 70.74 & 74.17 \\
ProLoG & \textbf{78.25} & 70.51 & 74.18 \\
\textbf{FIRE (ours)} & \underline{77.97} & \underline{71.40} & \textbf{74.54} \\
95\% confidence interval & $\pm$0.17 & $\pm$0.06 & $\pm$0.06 \\
\bottomrule
\end{tabular}
\hfill
\begin{tabular}[t]{l cc|c}
\multicolumn{4}{c}{\textbf{Caltech101}} \\
\toprule
Method & Base & Novel & HM \\
\midrule
CLIP & 96.84 & 94.00 & 95.40 \\
CoOp & 98.00 & 89.81 & 93.73 \\
CoCoOp & 97.96 & 93.81 & 95.84 \\
MaPLe & 97.74 & 94.36 & 96.02 \\
PromptSRC & 98.10 & 94.03 & 96.02 \\
MMA & 98.40 & 94.00 & 96.15 \\
APEX & 98.18 & \textbf{95.06} & 96.59 \\
2SFS & \underline{98.71} & 94.43 & 96.52 \\
RMAdapter & 98.40 & 94.27 & 96.26 \\
HPT & 98.37 & \underline{94.98} & \underline{96.65} \\
ProLoG & 98.18 & 94.65 & 96.38 \\
\textbf{FIRE (ours)} & \textbf{98.97} & 94.73 & \textbf{96.80} \\
95\% confidence interval & $\pm$0.15 & $\pm$0.35 & $\pm$0.19 \\
\bottomrule
\end{tabular}
}

\vspace{0.15in}

\resizebox{\textwidth}{!}{
\begin{tabular}[t]{l cc|c}
\multicolumn{4}{c}{\textbf{OxfordPets}} \\
\toprule
Method & Base & Novel & HM \\
\midrule
CLIP & 91.17 & 97.26 & 94.12 \\
CoOp & 93.67 & 95.29 & 94.47 \\
CoCoOp & 95.20 & 97.69 & 96.43 \\
MaPLe & 95.43 & 97.76 & 96.58 \\
PromptSRC & 95.33 & 97.30 & 96.30 \\
MMA & 95.40 & \underline{98.07} & 96.72 \\
APEX & 95.11 & 97.27 & 96.18 \\
2SFS & 95.32 & 97.82 & 96.55 \\
RMAdapter & 95.70 & \textbf{98.10} & \underline{96.89} \\
HPT & 95.78 & 97.65 & 96.71 \\
ProLoG & \underline{95.92} & 98.01 & \textbf{96.95} \\
\textbf{FIRE (ours)} & \textbf{95.97} & 97.73 & 96.84 \\
95\% confidence interval & $\pm$0.15 & $\pm$0.07 & $\pm$0.09 \\
\bottomrule
\end{tabular}
\hfill
\begin{tabular}[t]{l cc|c}
\multicolumn{4}{c}{\textbf{StanfordCars}} \\
\toprule
Method & Base & Novel & HM \\
\midrule
CLIP & 63.37 & 74.89 & 68.65 \\
CoOp & 78.12 & 60.40 & 68.13 \\
CoCoOp & 70.49 & 73.59 & 72.01 \\
MaPLe & 72.94 & 74.00 & 73.47 \\
PromptSRC & 78.27 & 74.97 & 76.58 \\
MMA & 78.50 & 73.10 & 75.70 \\
APEX & 80.53 & 75.08 & 77.71 \\
2SFS & \textbf{82.50} & 74.80 & \underline{78.46} \\
RMAdapter & 80.60 & \underline{75.10} & 77.75 \\
HPT & 76.95 & 74.23 & 75.57 \\
ProLoG & 80.78 & 73.77 & 77.12 \\
\textbf{FIRE (ours)} & \underline{81.67} & \textbf{75.60} & \textbf{78.52} \\
95\% confidence interval & $\pm$0.28 & $\pm$0.13 & $\pm$0.10 \\
\bottomrule
\end{tabular}
\hfill
\begin{tabular}[t]{l cc|c}
\multicolumn{4}{c}{\textbf{Flowers102}} \\
\toprule
Method & Base & Novel & HM \\
\midrule
CLIP & 72.08 & 77.80 & 74.83 \\
CoOp & 97.60 & 59.67 & 74.06 \\
CoCoOp & 94.87 & 71.75 & 81.71 \\
MaPLe & 95.92 & 72.46 & 82.56 \\
PromptSRC & 98.07 & 76.50 & 85.95 \\
MMA & 97.77 & 75.93 & 85.48 \\
APEX & 97.47 & 77.58 & 86.40 \\
2SFS & \underline{98.29} & 76.17 & 85.83 \\
RMAdapter & 98.10 & 77.47 & 86.52 \\
HPT & 98.17 & \textbf{78.37} & \textbf{87.16} \\
ProLoG & 98.10 & 77.48 & 86.58 \\
\textbf{FIRE (ours)} & \textbf{98.83} & \underline{77.93} & \underline{87.14} \\
95\% confidence interval & $\pm$0.35 & $\pm$0.25 & $\pm$0.13 \\
\bottomrule
\end{tabular}
}

\vspace{0.15in}

\resizebox{\textwidth}{!}{
\begin{tabular}[t]{l cc|c}
\multicolumn{4}{c}{\textbf{Food101}} \\
\toprule
Method & Base & Novel & HM \\
\midrule
CLIP & 90.10 & 91.22 & 90.66 \\
CoOp & 88.33 & 82.26 & 85.19 \\
CoCoOp & 90.70 & 91.29 & 90.99 \\
MaPLe & \underline{90.71} & \underline{92.05} & \textbf{91.38} \\
PromptSRC & 90.67 & 91.53 & 91.10 \\
MMA & 90.13 & 91.30 & 90.71 \\
APEX & 89.60 & \textbf{92.06} & 90.81 \\
2SFS & 89.11 & 91.34 & 90.21 \\
RMAdapter & 90.53 & 91.67 & 91.10 \\
HPT & 90.46 & 91.57 & 91.01 \\
ProLoG & 90.68 & 91.86 & \underline{91.27} \\
\textbf{FIRE (ours)} & \textbf{90.77} & 91.67 & 91.22 \\
95\% confidence interval & $\pm$0.15 & $\pm$0.07 & $\pm$0.07 \\
\bottomrule
\end{tabular}
\hfill
\begin{tabular}[t]{l cc|c}
\multicolumn{4}{c}{\textbf{FGVC Aircraft}} \\
\toprule
Method & Base & Novel & HM \\
\midrule
CLIP & 27.19 & 36.29 & 31.09 \\
CoOp & 40.44 & 22.30 & 28.75 \\
CoCoOp & 33.41 & 23.71 & 27.74 \\
MaPLe & 37.44 & 35.61 & 36.50 \\
PromptSRC & 42.73 & 37.87 & 40.15 \\
MMA & 40.57 & 36.33 & 38.33 \\
APEX & 42.69 & 35.21 & 38.59 \\
2SFS & \textbf{47.48} & 35.51 & \underline{40.63} \\
RMAdapter & 43.20 & 37.20 & 39.76 \\
HPT & 42.68 & \underline{38.13} & 40.28 \\
ProLoG & 43.43 & 37.76 & 40.39 \\
\textbf{FIRE (ours)} & \underline{46.70} & \textbf{38.97} & \textbf{42.49} \\
95\% confidence interval & $\pm$0.45 & $\pm$0.60 & $\pm$0.35 \\
\bottomrule
\end{tabular}
\hfill
\begin{tabular}[t]{l cc|c}
\multicolumn{4}{c}{\textbf{SUN397}} \\
\toprule
Method & Base & Novel & HM \\
\midrule
CLIP & 69.36 & 75.35 & 72.23 \\
CoOp & 80.60 & 65.89 & 72.51 \\
CoCoOp & 79.74 & 76.86 & 78.27 \\
MaPLe & 80.82 & 78.70 & 79.75 \\
PromptSRC & 82.67 & 78.47 & 80.52 \\
MMA & 82.27 & 78.57 & 80.38 \\
APEX & 81.17 & 78.98 & 80.06 \\
2SFS & 82.59 & 78.91 & 80.70 \\
RMAdapter & 82.87 & \textbf{79.97} & \underline{81.39} \\
HPT & 82.57 & 79.26 & 80.88 \\
ProLoG & \underline{83.02} & 78.76 & 80.83 \\
\textbf{FIRE (ours)} & \textbf{83.97} & \underline{79.37} & \textbf{81.61} \\
95\% confidence interval & $\pm$0.09 & $\pm$0.15 & $\pm$0.06 \\
\bottomrule
\end{tabular}
}

\vspace{0.15in}

\resizebox{\textwidth}{!}{
\begin{tabular}[t]{l cc|c}
\multicolumn{4}{c}{\textbf{DTD}} \\
\toprule
Method & Base & Novel & HM \\
\midrule
CLIP & 53.24 & 59.90 & 56.37 \\
CoOp & 79.44 & 41.18 & 54.24 \\
CoCoOp & 77.01 & 56.00 & 64.85 \\
MaPLe & 80.36 & 59.18 & 68.16 \\
PromptSRC & 83.37 & 62.97 & 71.75 \\
MMA & 83.20 & \underline{65.63} & 73.38 \\
APEX & 82.45 & 63.80 & 71.94 \\
2SFS & \underline{84.60} & 65.01 & \underline{73.52} \\
RMAdapter & 83.37 & \textbf{66.73} & \textbf{74.09} \\
HPT & 83.84 & 63.33 & 72.16 \\
ProLoG & 83.20 & 64.40 & 72.59 \\
\textbf{FIRE (ours)} & \textbf{84.63} & 64.33 & 73.10 \\
95\% confidence interval & $\pm$0.40 & $\pm$0.85 & $\pm$0.45 \\
\bottomrule
\end{tabular}
\hfill
\begin{tabular}[t]{l cc|c}
\multicolumn{4}{c}{\textbf{EuroSAT}} \\
\toprule
Method & Base & Novel & HM \\
\midrule
CLIP & 56.48 & 64.05 & 60.03 \\
CoOp & 92.19 & 54.74 & 68.69 \\
CoCoOp & 87.49 & 60.04 & 71.21 \\
MaPLe & 94.07 & 73.23 & 82.35 \\
PromptSRC & 92.90 & 73.90 & 82.32 \\
MMA & 85.46 & \underline{82.34} & 83.87 \\
APEX & 92.83 & 79.89 & \underline{85.88} \\
2SFS & \underline{96.91} & 67.09 & 79.29 \\
RMAdapter & 92.17 & 78.33 & 84.69 \\
HPT & 94.24 & 77.12 & 84.82 \\
ProLoG & 93.87 & 78.86 & 85.67 \\
\textbf{FIRE (ours)} & \textbf{96.97} & \textbf{86.70} & \textbf{91.55} \\
95\% confidence interval & $\pm$0.65 & $\pm$2.10 & $\pm$1.10 \\
\bottomrule
\end{tabular}
\hfill
\begin{tabular}[t]{l cc|c}
\multicolumn{4}{c}{\textbf{UCF101}} \\
\toprule
Method & Base & Novel & HM \\
\midrule
CLIP & 70.53 & 77.50 & 73.85 \\
CoOp & 84.69 & 56.05 & 67.46 \\
CoCoOp & 82.33 & 73.45 & 77.64 \\
MaPLe & 83.00 & 78.66 & 80.77 \\
PromptSRC & 87.10 & 78.80 & 82.74 \\
MMA & 86.23 & 80.03 & 82.20 \\
APEX & 86.74 & 78.37 & 82.34 \\
2SFS & \underline{87.85} & 78.19 & 82.74 \\
RMAdapter & 86.87 & \underline{80.63} & \underline{83.63} \\
HPT & 86.52 & 80.06 & 83.16 \\
ProLoG & 87.09 & 79.77 & 83.27 \\
\textbf{FIRE (ours)} & \textbf{88.67} & \textbf{80.93} & \textbf{84.62} \\
95\% confidence interval & $\pm$0.40 & $\pm$0.65 & $\pm$0.42 \\
\bottomrule
\end{tabular}
}
\caption{\textbf{Full Base-to-Novel generalization results on all 11 datasets with the ViT-B/16 backbone.} HM denotes the harmonic mean of base and novel accuracy. The best results are \textbf{bolded} and the second-best are \underline{underlined}. The last row of each block reports the 95\% confidence interval of FIRE over three random seeds.}
\label{tab:b2n_all}
\end{table*}


\begin{figure*}[t]
\centerline{\includegraphics[width=1\linewidth]{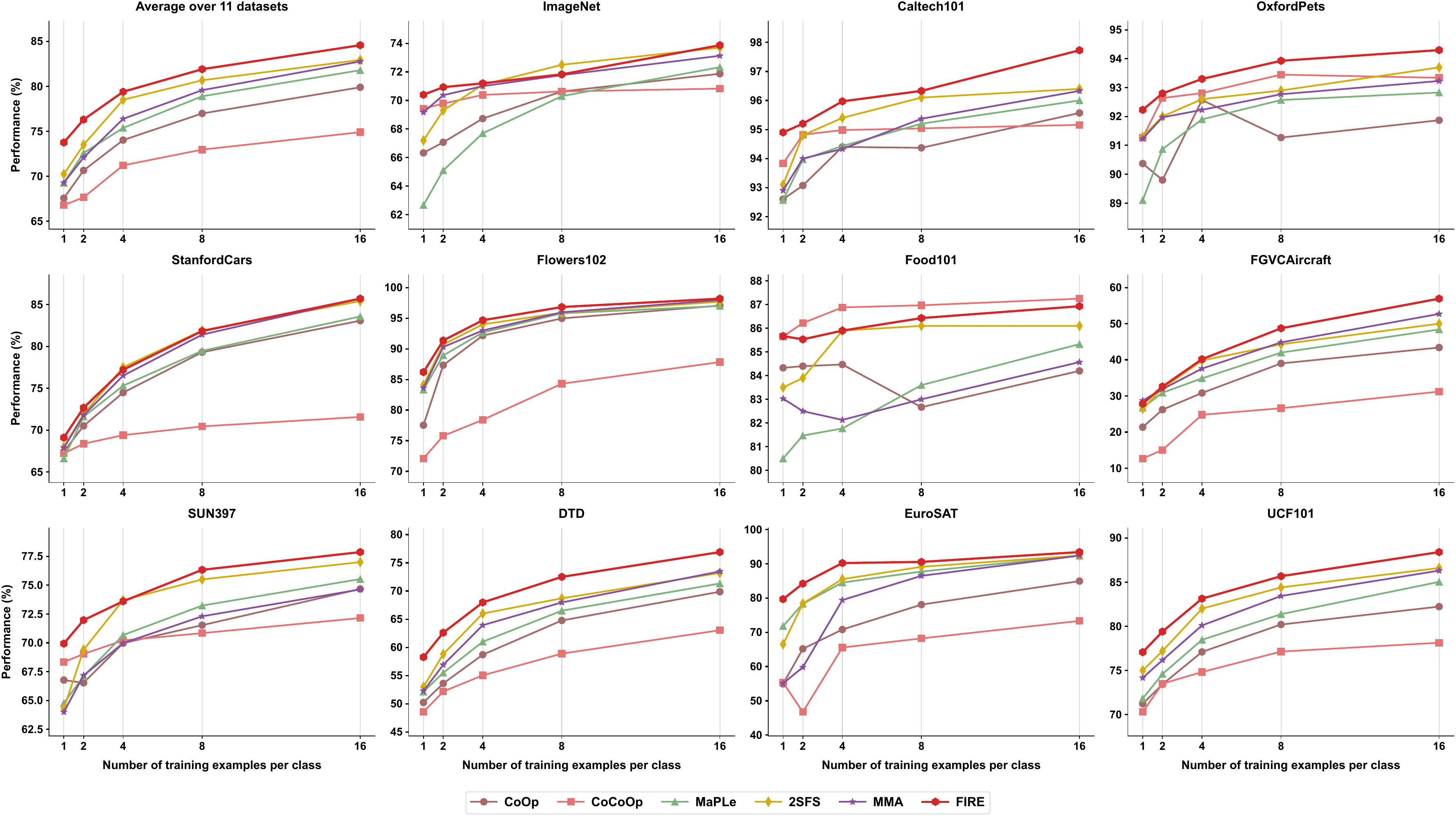}}
\caption{\textbf{Detailed few-shot learning performance across 11 downstream datasets.} We report the complete results of FIRE and previous methods (CoOp, CoCoOp, MaPLe, MMA, and 2SFS) under 1, 2, 4, 8, and 16-shot settings, together with the average over all datasets.}
\label{fig:fewshot_all}
\end{figure*}

\subsection{Detailed Few-Shot Results}
\label{sec:more_fs}
Fig.~\ref{fig:fewshot_all} presents the complete few-shot comparison on all 11 datasets. FIRE achieves the best average accuracy at every shot level, reaching 73.53\%, 76.26\%, 79.14\%, 81.75\%, and 84.47\% under the 1, 2, 4, 8, and 16-shot settings, respectively, with the most pronounced margins in the 1-shot and 2-shot regimes. The advantage is especially clear on challenging low-resource datasets such as DTD and EuroSAT.

We attribute this behavior to the same mechanisms analyzed in the main paper: keeping the encoders and the multimodal memory frozen and optimizing only the $4D$ calibration parameters sharply limits the hypothesis space, which mitigates overfitting when supervision is scarce, while the retrieval-consistency bound prevents unreliable semantic evidence from dominating the prediction. As the number of shots grows, the calibrated branch benefits from more accurate visual prototypes in the memory keys, and FIRE maintains its lead without saturating earlier than the baselines.


\end{document}